\documentclass[letterpaper]{article} % DO NOT CHANGE THIS
\usepackage{aaai2027}  % DO NOT CHANGE THIS
\usepackage[hyphens]{url}  % DO NOT CHANGE THIS
\usepackage{amsmath}
\usepackage{multirow}
\usepackage{graphicx} % DO NOT CHANGE THIS
\usepackage{natbib}  % DO NOT CHANGE THIS AND DO NOT ADD ANY OPTIONS TO IT
\usepackage{caption} % DO NOT CHANGE THIS AND DO NOT ADD ANY OPTIONS TO IT
\usepackage{algorithm}
\usepackage{algorithmic}

\usepackage{newfloat}
\usepackage{listings}
\DeclareCaptionStyle{ruled}{labelfont=normalfont,labelsep=colon,strut=off} % DO NOT CHANGE THIS
\floatstyle{ruled}
\newfloat{listing}{tb}{lst}{}
\floatname{listing}{Listing}

\usepackage{booktabs}

\title{DCGS: Diffusion-Prior-Guided Controllable Style Transfer \\ for 3D Gaussian Splatting}
\author{
    Boyu He\textsuperscript{\rm 1}, Yunfan Ye\textsuperscript{\rm 2,3}\corresponding, Xichen Tan\textsuperscript{\rm 1}\corresponding, Zhiping Cai\textsuperscript{\rm 1}\corresponding
}
\affiliations{
    \textsuperscript{\rm 1}College of Computer Science and Technology, National University of Defense Technology \\
    \textsuperscript{\rm 2}School of Design, Hunan University \\
    \textsuperscript{\rm 3}Lushan Laboratory, Yuelushan Center for Industrial Innovation
}

\makeatletter
\let\aaai@original@maketitle\@maketitle
\def\@maketitle{%
    \aaai@original@maketitle
    \vskip 0.25em
    \begingroup
    \centering
    \includegraphics[width=0.85\textwidth]{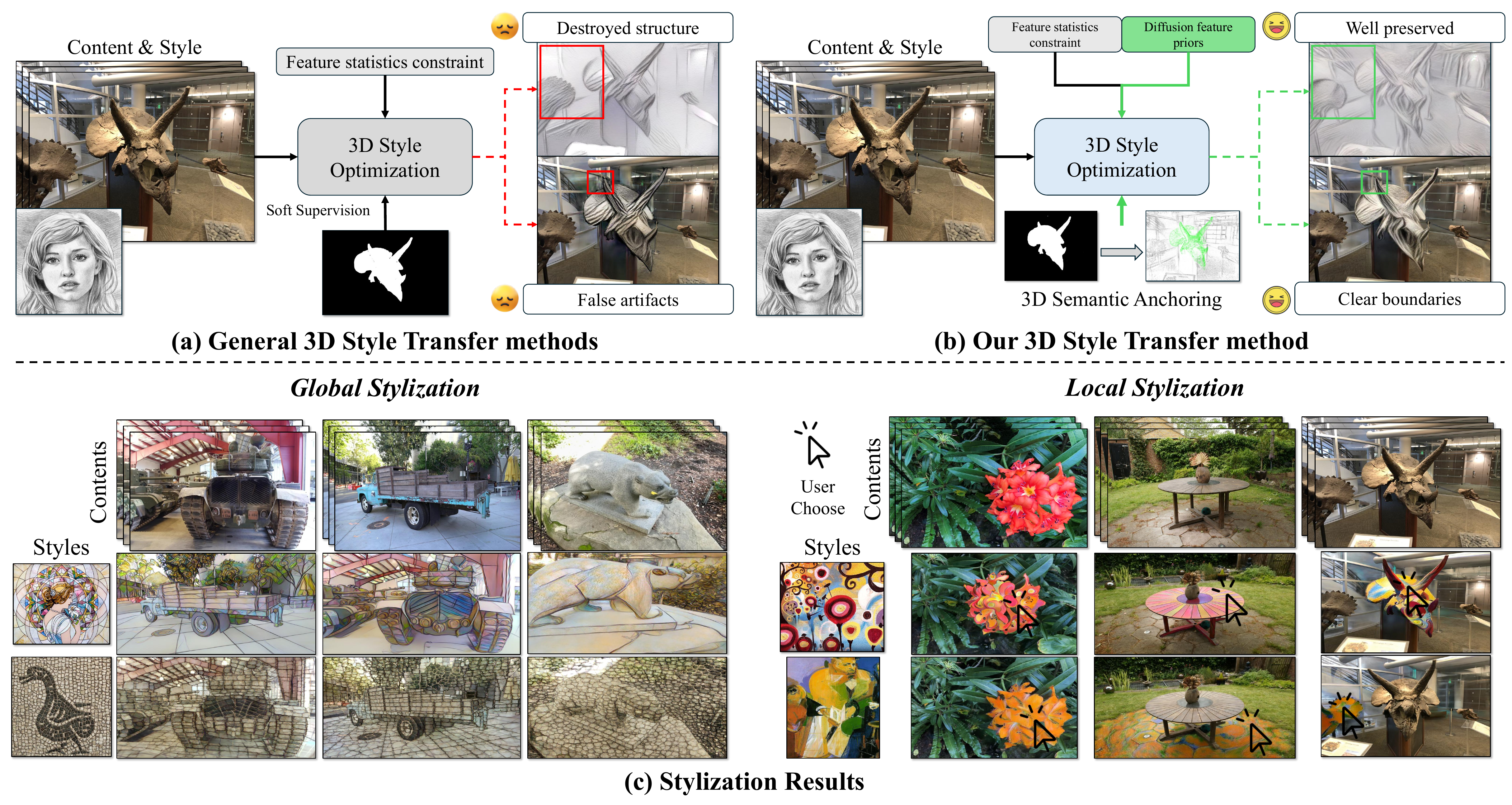}\par
    \captionof{figure}{\textbf{(a)} Prior 3D stylization methods commonly use features from pre-trained models for style matching and image-space masks for local editing; without semantic context or explicit 3D anchoring, these signals can cause structural degradation, imprecise local control, and boundary leakage.
	    \textbf{(b)} DCGS uses diffusion priors to guide feature matching and lifts 2D masks into primitive-level 3D semantic labels, enabling high-quality stylization with precise local control.
	    \textbf{(c)} Representative global and local stylization results produced by our method.}
    \label{fig:teaser}
    \endgroup
}
\makeatother

\begin{document}

\maketitle

\begin{abstract}
    3D Gaussian Splatting (3DGS) enables efficient, high-fidelity scene
    representation, creating new opportunities for interactive 3D content
    editing and artistic creation. However, high-quality and controllable style transfer for 3DGS remains challenging. Existing approaches often use context-agnostic style supervision or image-level masks for local control. Because these signals do not explicitly align style regions with 3D scene semantics, they can yield mismatched style patterns, structural distortions, and style leakage into nearby regions. 
    To address this, we propose DCGS, a diffusion-prior-guided framework for controllable 3DGS style transfer, supporting both global and local stylization. DCGS combines geometry-aware refinement, primitive-level semantic anchoring, and context-aware style matching. It first stabilizes the reconstructed 3DGS by suppressing abnormally broad, low-opacity Gaussian primitives, then lifts user-specified 2D masks into editable Gaussian regions for local control. 
    Finally, a two-stage process uses diffusion priors for color initialization and style optimization, improving stylization quality.
    Experiments show that, compared with existing NeRF-based and 3DGS-based style transfer methods, DCGS produces faithful artistic textures, maintains stable geometry, reduces semantic mismatches and boundary leakage, and supports flexible local control. 
\end{abstract}

% Uncomment the following to link to your code, datasets, an extended version or similar.
% You must keep this block between (not within) the abstract and the main body of the paper.
\begin{links}
    \link{Code}{https://github.com/iiiiiiiword/DCGS}
    % \link{Datasets}{https://aaai.org/example/datasets}
    % \link{Extended version}{https://aaai.org/example/extended-version}
\end{links}

\section{Introduction}
The rapid growth of Virtual and Augmented Reality (VR/AR) has increased the
need for editable 3D content, enabling users not only to reconstruct scenes but
also to create stylized and controllable artistic assets. Although 3D
reconstruction has become more accessible, stylizing a reconstructed scene is
still difficult for non-expert users. A practical 3D stylization method should
transfer rich artistic textures, support object-level local stylization, preserve
non-target regions, and keep the scene geometry stable across views. These
requirements make 3D style transfer more challenging than standard 2D image stylization, which typically operates on a single image.

Different 3D representations offer distinct trade-offs for stylization. Early
mesh-based~\cite{kato2018neural,michel2022text2mesh} and point-based
methods~\cite{cao2020psnet,huang2021learning} may suffer from UV artifacts or sparse geometry, while Neural Radiance Fields
(NeRFs)~\cite{mildenhall2021nerf} provide high visual quality but are costly
to render and less convenient for local stylization. 3D Gaussian Splatting
(3DGS)~\cite{kerbl20233d} offers an attractive alternative: it represents a
scene with explicit Gaussian primitives, enabling efficient rendering and
direct primitive-level manipulation.

However, controllable 3DGS stylization remains challenging. First, local
control is still imprecise. Feature-learning methods
\cite{ye2024gaussian,xu2026ssgaussian} introduce extra memory cost and soft
boundaries, while 2D mask-based or direct primitive-selection methods
\cite{zhang2025stylizedgs,liu2025abc} may fail to identify the editable
3D primitives cleanly. Second, style optimization can expose reconstruction
artifacts. Large, low-opacity Gaussians in distant background regions are often
barely visible in the original scene, but may turn into floaters after their
colors or opacities are updated. Third, style matching is often context-agnostic:
nearest-neighbor feature matching (NNFM) on features extracted by a pre-trained
VGG model~\cite{zhang2022arf,zhang2025stylizedgs} mainly captures local
texture similarity and can select style anchors from unrelated regions, causing
semantic leakage or structural degradation. Diffusion models
provide useful contextual priors~\cite{zhang2025training,fang2025efficient},
but how to use them for controllable 3DGS stylization while preserving geometry is still under-explored.

In this paper, we introduce \textbf{DCGS}, a diffusion-prior-guided framework
for controllable 3DGS stylization, as shown in Figure~\ref{fig:teaser}. DCGS
first applies Scale-Aware Geometry Refinement (SAGR) to remove unstable, low-opacity floaters while preserving coarse background structures. For local
  control, depth-aware multi-view voting lifts propagated 2D masks
  to target/non-target Gaussian labels, so only target Gaussians are updated
  during local stylization. Stylization is then performed in two stages. A diffusion-guided
Color Warm-up initializes Gaussian colors with coarse style targets. We then
extract VGG features from rendered and style image, and use Context-Aware
Sparse Nearest Neighbor Feature Matching (CAS-NNFM) to select style anchors
using diffusion context, with color compatibility as an auxiliary cue. 
Our main contributions are:

\begin{itemize}
    \item We introduce a diffusion-prior-guided 3DGS stylization framework that
          supports both global scene stylization and user-specified local stylization.
    \item We build a primitive-level 3D semantic anchoring strategy with
          depth-aware voting, enabling local control through
          target/non-target primitive labels.
    \item We introduce CAS-NNFM to guide VGG feature matching with diffusion context, favoring semantically compatible style anchors while improving matching efficiency through sparse anchor sampling.
\end{itemize}

\begin{figure*}[!t]
    \centering
    \includegraphics[width=1.0\linewidth]{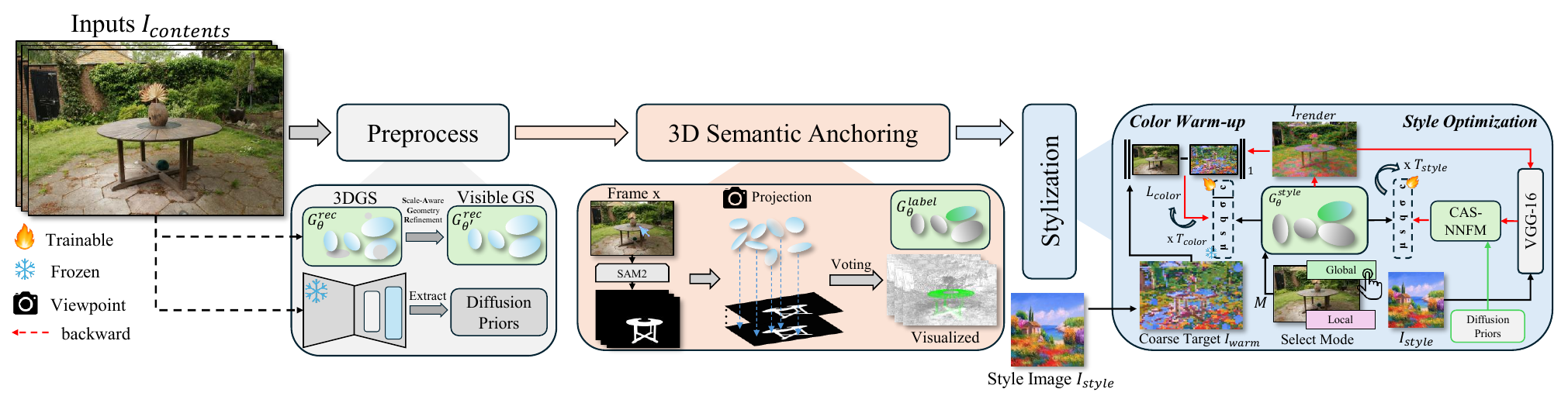}
	    \caption{\textbf{Overall framework.} SAGR refines the reconstructed 3DGS, while diffusion features provide contextual priors. For local stylization, 3D Semantic Anchoring maps SAM 2 masks to Gaussian primitives through multi-view voting. Stylization is performed in two stages: Color Warm-up followed by Style Optimization with CAS-NNFM.}
	    \label{fig:pipeline}
\end{figure*}

\section{Related Work}
\noindent\textbf{Image Style Transfer.}
Classical methods describe style using statistics of features extracted by a pre-trained VGG model~\cite{gatys2015neural,huang2017arbitrary,li2017universal}.
Nearest-neighbor feature matching transfers local textures by matching content
and style features~\cite{kolkin2022neural}. Recent diffusion-based methods use
diffusion features as semantic and structural
cues~\cite{chung2024style,zhou2025attention,he2026stylegallery,zhang2026paint}.
However, applying these single-image methods independently to rendered views
can produce inconsistent stylization.

\noindent\textbf{3D Scene Stylization.}
3D style transfer has been studied on meshes, point clouds, and
NeRFs~\cite{yin20213dstylenet,huang2021learning,chiang2022stylizing,huang2022stylizednerf,zhang2022arf,zhang2023ref}.
3D Gaussian Splatting~\cite{kerbl20233d} enables faster rendering and has
led to optimization-based~\cite{galerne2025sgsst} and
feed-forward~\cite{liu2024stylegaussian,fang2025a3gs} stylization methods.
However, VGG-based nearest-neighbor feature matching used by several
optimization-based 3D stylization methods~\cite{zhang2022arf,zhang2025stylizedgs}
selects style anchors mainly by local feature similarity and does not explicitly
determine which reference region should guide each rendered pixel. It can
therefore transfer patterns from semantically unrelated regions, causing
semantic mismatches or structural artifacts.

In DCGS, we retain VGG feature matching but use diffusion priors to guide the style-anchor search toward semantically compatible regions.

\noindent\textbf{Controllable 3D Stylization.}
Methods use learned Gaussian semantics or mask-conditioned objectives for local
control, but clean primitive-level boundaries remain
challenging~\cite{lin2025multi,zhang2025stylizedgs,liu2025abc}.
StyleSplat~\cite{jain2024stylesplat} learns per-Gaussian features and a
classifier. DCGS instead assigns
fixed binary labels through depth-aware voting without
scene-specific semantic training and freezes non-target primitives.

\section{Method}
\subsection{Preliminaries}
\noindent \textbf{3D Gaussian Splatting.}
3DGS~\cite{kerbl20233d} represents a scene with explicit Gaussian primitives
$\Theta=\{(\mu_i,s_i,q_i,\alpha_i,c_i)\}_{i=1}^{N}$, where each primitive has a
center, scale, rotation, opacity, and Spherical Harmonics (SH) color coefficients. For a pixel $p$, the rendered
color is computed by alpha blending the ordered projected Gaussians:
\begin{equation}
    \boldsymbol{C}(p) = \sum_{i \in \mathcal{N}(p)} T_i(p) a_i(p) {c}_i({v}),
    \label{eq:rendering}
\end{equation}
where $\mathcal{N}(p)$ is the ordered set of overlapping Gaussians, $a_i(p)$ is
the projected alpha, $c_i({v})$ is the view-dependent SH color, and
$T_i(p)=\prod_{j=1}^{i-1}(1-a_j(p))$ is the accumulated transmittance.

\noindent \textbf{Diffusion Priors.}
Stable Diffusion~\cite{rombach2022high} learns visual priors through denoising,
and its intermediate U-Net features contain useful semantic and structural cues
for correspondence and editing~\cite{tang2023emergent,deng2023z,chung2024style}.
In DCGS, we extract these features from rendered content views and the style
image. 
These features do not directly define the style loss. Instead, they provide context cues for building coarse color targets in Color Warm-up and for guiding VGG feature matching toward contextually compatible style anchors in CAS-NNFM.

\subsection{Pipeline Overview}
DCGS takes a reconstructed 3DGS, content views, and a reference style image as
input, and supports both global and local stylization. As shown in
Figure~\ref{fig:pipeline}, we first apply Scale-Aware Geometry Refinement (SAGR)
and extract diffusion U-Net features from the input images as contextual priors. For local stylization,
2D masks are lifted to primitive-level semantic labels through depth-aware voting, defining the editable 3D region. 
Stylization is then performed in two stages. Color Warm-up first initializes Gaussian colors using coarse color targets derived from diffusion features. We then extract VGG features from rendered and style images and use Context-Aware Sparse NNFM (CAS-NNFM) to refine artistic details by selecting semantically compatible style anchors using diffusion context, with color compatibility as an auxiliary cue.

\begin{figure*}[t]
    \centering
    \includegraphics[width=1.0\linewidth]{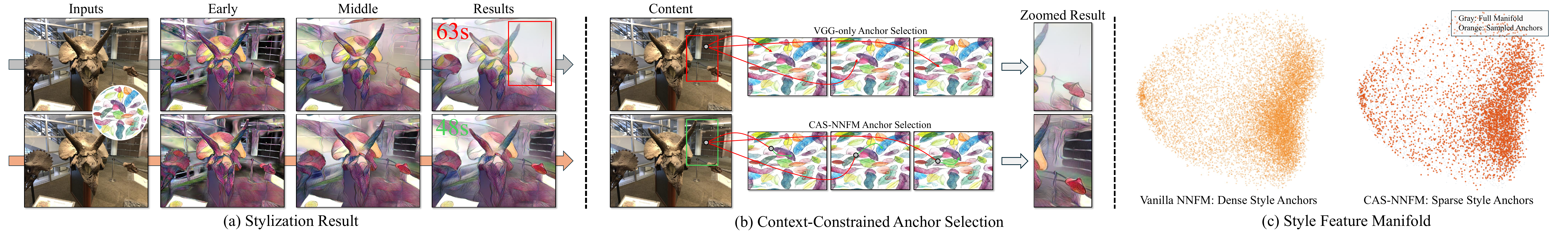}
    \caption{\textbf{Analysis of CAS-NNFM in style optimization.}
        \textbf{(a)} VGG-only NNFM (top) can introduce context-incompatible targets and visible artifacts, while CAS-NNFM (bottom) preserves cleaner structures.
        \textbf{(b)} Context-constrained anchor selection. Red arrows show vanilla NNFM matches based only on VGG similarity, while green arrows show CAS-NNFM matches guided by diffusion context, with color compatibility as an auxiliary cue.
        \textbf{(c)} Style feature manifold. Sparse CAS-NNFM samples anchors that still cover the main style feature manifold, rather than matching all valid style locations. \textbf{(Please zoom in for a better view.)}}
    \label{fig:style-op}
\end{figure*}

\subsection{Scale-Aware Geometry Refinement}
Ambiguous gradients in weakly observed or textureless regions may cause 3DGS optimization to retain broad, low-opacity Gaussians that become visible as floaters after stylization, producing cluttered renderings. 
SAGR identifies such candidates beforehand using the Scale-Opacity
Ratio (SOR), the largest principal-axis scale relative to opacity:
\begin{equation}
    SOR_i = \frac{\max(s_{i,x},s_{i,y},s_{i,z})}{\alpha_i+\epsilon_\alpha},
\end{equation}
where $s_{i,x}$, $s_{i,y}$, and $s_{i,z}$ are the three principal-axis scales
of Gaussian $i$, $\alpha_i$ is its opacity, and $\epsilon_\alpha$ is a small
stability constant. 
To robustly isolate unusually high SOR values, we log-transform the scores to reduce skewness and use the median absolute deviation (MAD) to define an adaptive threshold. 
Let
$z_i=\log(SOR_i)$, $m=\operatorname{median}_i(z_i)$, and
$\sigma_{\mathrm{mad}}=\operatorname{median}_i(|z_i-m|)$.
Gaussian $i$ is marked as a pruning candidate if
\begin{equation}
    z_i > m+\lambda_{\mathrm{SOR}}\sigma_{\mathrm{mad}}.
\end{equation}
Here $\lambda_{\mathrm{SOR}}$ controls pruning aggressiveness (smaller is more aggressive). We cap the pruning ratio at $\rho_{\max}=0.2$ (20\%).

\subsection{3D Semantic Anchoring}
\label{sec:semantic_anchoring}
For local stylization, a labeled 2D pixel constrains a camera ray rather than
a unique Gaussian. Naively lifting masks can therefore label both surface and
occluded primitives along the ray and propagate mask errors into 3D. Learned
semantic fields from 2D masks~\cite{ye2024gaussian,xu2026ssgaussian} can reduce
this ambiguity but require additional training.

To obtain binary Gaussian labels without extra training, we use depth-aware multi-view voting. Given user clicks in one content view, SAM 2~\cite{ravi2024sam} propagates a binary target mask to the training views. For
Gaussian $i$ in view $v$, we project its center to pixel ${p}_{i,v}$ and
compute the difference between its projected depth and the rendered surface
depth, $\Delta d_{i,v}=|d_{i,v}^{\mathrm{proj}}-d_{i,v}^{\mathrm{surf}}|$. We
define its depth-aware vote weight as:
\begin{equation}
    w_{i,v} =
    \begin{cases}
         \exp\left(-\frac{\Delta d_{i,v}^{2}}{\tau_{d,v}^{2}}\right), & \text{if } \Delta d_{i,v} \le \tau_{d,v}, \\
        0,                                                                          & \text{otherwise}
    \end{cases}
    \label{eq:semantic_vote_weight}
\end{equation}
where $\tau_{d,v}$ is set dynamically from the target-mask depth deviations
in view $v$. The depth-aware weighting retains only surface-consistent
projected votes, preventing a mask label from passing through the full camera ray.
Across $V$ views, the target score of primitive $i$ is:
\begin{equation}
    P_i =
    \frac{\sum_{v=1}^{V} w_{i,v} M_v({p}_{i,v})}
    {\sum_{v=1}^{V} w_{i,v} + \epsilon},
\end{equation}
where $M_v({p}_{i,v})$ is the propagated binary mask value at the
projected pixel and $\epsilon$ is a small stability constant. We label
primitive $i$ as target if $P_i>\eta$.

During local optimization, only target primitives are updated; non-target primitives are frozen to preserve the surrounding scene. Details of $\tau_{d,v}$ and $\eta$ are provided in the supplementary material.

\subsection{Color Warm-up}
Before the main style optimization, Color Warm-up shifts the Gaussian colors
toward the reference style using diffusion-guided coarse targets, while keeping
the scene geometry fixed.
We build a coarse warm-up target $I_{\mathrm{warm}}$ for each rendered content
view. For each content pixel, we retrieve a style pixel primarily by diffusion
U-Net feature similarity, with RGB color serving as an auxiliary cue. Placing
the retrieved color at the corresponding content location yields a coarse target
that preserves the content layout while shifting its color distribution toward
the reference style.

During warm-up, we keep the non-color Gaussian parameters $(\mu, s, q, \alpha)$
fixed and optimize only the SH color coefficients $c$ against this target:
\begin{equation}
    \mathcal{L}_{\mathrm{color}} =
    \left\| I_{\mathrm{render}}(\Theta_{\mathrm{c}}) - I_{\mathrm{warm}} \right\|_1,
\end{equation}
where $\Theta_{\mathrm{c}}$ denotes the optimizable color coefficients.
The optimized colors initialize the subsequent style optimization.

\subsection{Style Optimization with CAS-NNFM}
\begin{figure*}[t]
    \centering
    \includegraphics[width=0.9\linewidth]{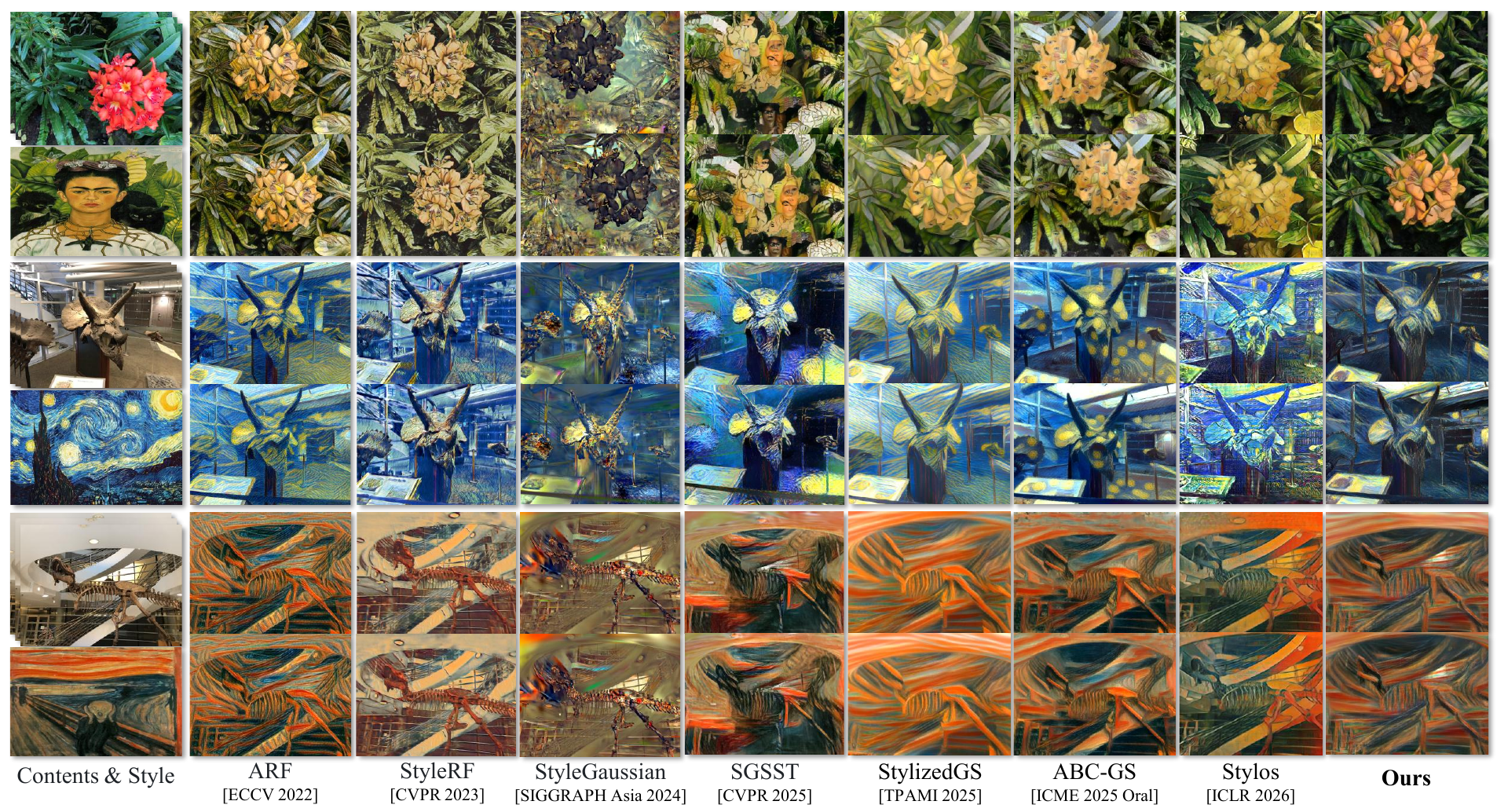}
    \caption{\textbf{Qualitative comparisons with recent state-of-the-art methods on the LLFF dataset.}
        Compared to existing NeRF-based and 3DGS-based approaches, DCGS reduces semantic leakage and preserves 3D structural consistency. While baselines frequently suffer from incorrect texture assignments (e.g., facial features on flowers) or geometric collapse in abstract styles, our method maintains clear semantic boundaries and high-fidelity artistic transfer. \textbf{(Please zoom in for a better view.)}}
    \label{fig:quality-llff}
\end{figure*}

For each rendered pixel, conventional NNFM selects the most similar VGG feature
from the style image as its anchor. 
Because this criterion primarily captures local texture, it may retrieve anchors with incompatible semantic or structural context, damaging background structures (Figure~\ref{fig:style-op}(a)) or causing semantic leakage, such as facial patterns being transferred to flowers (Figure~\ref{fig:quality-llff}, first row). CAS-NNFM instead retains this texture-matching criterion and incorporates diffusion context and RGB information into the matching distance to favor anchors compatible with the rendered content (Figure~\ref{fig:style-op}(b)). To reduce matching cost, for each selected VGG block we uniformly pre-sample up to $K$ locations on its style-feature grid and keep them fixed during optimization. The coverage--cost trade-off of $K$ is analyzed in the
supplementary material.

Let $\mathcal{P}$ denote the set of rendered pixels optimized by the style loss.
For a rendered pixel $i\in\mathcal{P}$ and a sampled location $j$ on the style
feature grid, CAS-NNFM uses the matching distance:
\begin{equation}
    D(i,j) =
    d_{\cos}(F_i^r,F_j^s)
    + D_{\mathrm{ctx}}(i,j),
    \label{eq:cas_nnfm}
\end{equation}
where $F$ denotes VGG features and $d_{\cos}$ is the cosine distance. The
context term is
\begin{equation}
    D_{\mathrm{ctx}}(i,j) =
    \lambda_U d_{\cos}(U_i^r,U_j^s)
    + \lambda_C \left\|C_i^r-C_j^s\right\|_2^2.
\end{equation}
Here $U$ and $C$ denote diffusion U-Net features and RGB colors, respectively, both resized to the corresponding VGG feature grid; $\lambda_U$ and $\lambda_C$ are the corresponding weights; and superscripts $r$ and $s$ indicate rendered and style images.

After selecting $j_i^*=\arg\min_j D(i,j)$, we compute the style loss using
only VGG features:
\begin{equation}
    \mathcal{L}_{\mathrm{style}} =
    \frac{1}{|\mathcal{P}|}
    \sum_{i\in\mathcal{P}}
    d_{\cos}(F_i^r,F_{j_i^*}^{s}).
\end{equation}
The diffusion and RGB terms affect only style-anchor selection, while
texture transfer remains driven by VGG features. 

Let $\Omega$ denote the set of optimized Gaussian primitives. In global mode,
$\mathcal{P}$ and $\Omega$ contain all rendered pixels and retained primitives;
in local mode, they contain the projected target pixels and target primitives,
respectively. We preserve non-target pixels with the background consistency
loss:
\begin{equation}
    \mathcal{L}_{\mathrm{bg}} =
    \frac{1}{|\mathcal{P}_{\mathrm{bg}}|}
    \sum_{p\in\mathcal{P}_{\mathrm{bg}}}
    \left\|
    I_{\mathrm{render}}(p) -
    I_{\mathrm{ori}}(p)
    \right\|_1,
\end{equation}
where $\mathcal{P}_{\mathrm{bg}}$ denotes non-target pixels and
$I_{\mathrm{ori}}$ is the corresponding rendering before style optimization.

Style optimization primarily updates the SH color coefficients. Scales and
opacities are also allowed to vary slightly, but excessive deviations from their pre-stylization
values are penalized to prevent geometric instability. We also regularize the
rendered image with total variation:
\begingroup
\small
\begin{equation}
    \mathcal{L}_{\mathrm{reg}} =
    \frac{1}{|\Omega|}
    \sum_{i\in\Omega}\!
    \bigl(
    \|s_i-s_i^{(0)}\|_1+
    |\alpha_i-\alpha_i^{(0)}|
    \bigr)
    + \mathrm{TV}(I_{\mathrm{render}}).
\end{equation}
\endgroup
Here $s_i^{(0)}$ and $\alpha_i^{(0)}$ denote the scale and opacity of each
retained Gaussian before style optimization. 
The final objective is:
\begin{equation}
    \mathcal{L}_{\mathrm{total}} =
    \lambda_{\mathrm{sty}}\mathcal{L}_{\mathrm{style}}
    + \lambda_{\mathrm{reg}}\mathcal{L}_{\mathrm{reg}}
    + \lambda_{\mathrm{bg}}\mathcal{L}_{\mathrm{bg}} .
\end{equation}
Here $\lambda_{*}$ is the corresponding loss weight, and
$\mathcal{L}_{\mathrm{bg}}$ is used only in local mode.

\section{Experiments}
\subsection{Experimental Settings}
\label{sec:experimental_settings}
\noindent\textbf{Datasets.}
We evaluate on LLFF~\cite{mildenhall2019local}, Tanks \& Temples~\cite{knapitsch2017tanks}, Mip-NeRF 360~\cite{barron2022mip}, and Instruct-NeRF2NeRF~\cite{haque2023instruct}.
For global evaluation, we stylize 5 scenes in total from LLFF and Tanks \& Temples with 10 style images, yielding 50 cases.
For local evaluation, we perform 10 target-region stylizations on each of 3 scenes, yielding 30 cases.

\noindent\textbf{Implementation.}
We use Stable Diffusion 1.5~\cite{rombach2022high} and extract diffusion
features from the third U-Net upsampling block after one forward diffusion
step; VGG-16~\cite{simonyan2014very} blocks 2 and 3 provide style features.
We optimize 100 steps for color warm-up and 700 steps for style optimization on an NVIDIA RTX 4090 GPU.
Unless otherwise stated, fixed hyperparameters are shared across scenes. We set
$\lambda_{\mathrm{SOR}}=2.0$,
$\epsilon_\alpha=10^{-5}$, and $\eta=0.85$; the depth
tolerance $\tau_{d,v}$ is computed dynamically per view; details are provided
in the supplementary material. For CAS-NNFM, we use
$K=4096$, $\lambda_U=1.0$, and $\lambda_C=0.25$. The loss weights are
$\lambda_{\mathrm{sty}}=5.0$, $\lambda_{\mathrm{reg}}=1.0$, and
$\lambda_{\mathrm{bg}}=100.0$.

\begin{figure*}[t]
    \centering
    \includegraphics[width=0.9\linewidth]{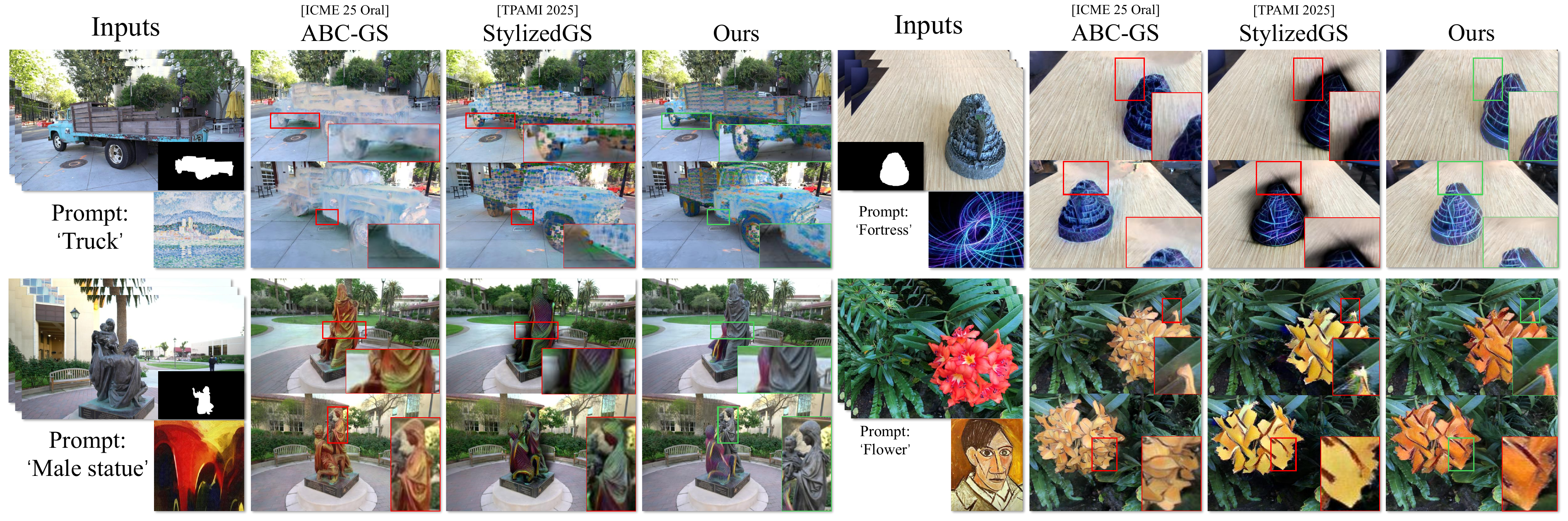}
    \caption{\textbf{Qualitative comparisons with style transfer methods that support local style transfer.} Compared with existing methods, our approach achieves high-quality stylization, better preserves non-target regions, and enables more precise local control. Red boxes highlight baseline failure regions, and green boxes indicate the corresponding regions in our result.}
    \label{fig:quality-local}
\end{figure*}

\begin{table*}[t]
    \centering
    \renewcommand{\arraystretch}{1.0}
    \setlength{\tabcolsep}{6pt}
    \caption{\textbf{Quantitative comparison with state-of-the-art methods.} The best results are shown in \textbf{bold}.}
    \label{tab:quantitative-comparison}
    \resizebox{0.8\textwidth}{!}{%
        \begin{tabular}{lc|cccccccc}
            \toprule
            \multicolumn{2}{c|}{\textbf{Metrics}} & ARF                      & StyleRF & StyleGaussian & SGSST  & StylizedGS & ABC-GS & Stylos & Ours                     \\
            \midrule
            \multirow{3}{*}{Quality}
                                                  & ArtFID $\downarrow$      & 47.249  & 64.593        & 62.415 & 56.623  & 38.187 & 42.518 & 62.904 & \textbf{35.184} \\
                                                  & SSIM $\uparrow$          & 0.3584  & 0.2678        & 0.3334 & 0.3251  & 0.5606 & 0.5697 & 0.3159 & \textbf{0.5791} \\
                                                  & DISTS $\downarrow$       & 0.3863  & 0.4269        & 0.3839 & 0.3718  & 0.3466 & 0.3585 & 0.3528 & \textbf{0.3277} \\
            \midrule
            \multirow{2}{*}{\shortstack{Short-range\\Consistency}}
                                                  & LPIPS $\downarrow$       & 0.1978  & 0.2102        & 0.0977 & 0.0957 & 0.0717 & 0.1025  & 0.0694 & \textbf{0.0642} \\
                                                  & RMSE $\downarrow$        & 0.1464  & 0.1629        & 0.0954 & 0.1072 & 0.0578 & 0.0699  & 0.0623 & \textbf{0.0541} \\
            \midrule
            \multirow{2}{*}{\shortstack{Long-range\\Consistency}}
                                                  & LPIPS $\downarrow$       & 0.1532  & 0.2637        & 0.0984 & 0.1054 & 0.1021 & 0.1415  & 0.1681 & \textbf{0.0862} \\
                                                  & RMSE $\downarrow$        & 0.2166  & 0.2719        & 0.2362 & 0.2566 & 0.1817 & 0.1794  & 0.1624 & \textbf{0.1576} \\
            \bottomrule
        \end{tabular}}
\end{table*}

\noindent\textbf{Metrics.}
We measure global stylization quality using ArtFID~\cite{wright2022artfid}. For local stylization,
we use the foreground VGG Gram-matrix distance~\cite{gatys2015neural} between the stylized target
region and the reference style.
We evaluate content preservation with SSIM~\cite{wang2004image} and
DISTS~\cite{ding2020image}. Following StyleRF~\cite{liu2023stylerf}, we
measure short- and long-range view consistency with optical-flow-based
LPIPS~\cite{zhang2018unreasonable} and RMSE at 1- and 7-frame intervals. For local
preservation, BG-PSNR, BG-SSIM, and BG-LPIPS compare the locally stylized and
original renderings over non-target pixels.
Boundary Leakage Error measures changes in the outer band of the target mask:
\begin{equation}
    \begin{aligned}
        E_{\mathrm{leak}}          & =
        \frac{1}{|\mathcal{R}_{\mathrm{out}}|}
        \sum_{{p} \in \mathcal{R}_{\mathrm{out}}}
        \left\|
        I_{\mathrm{local}}({p}) -
        I_{\mathrm{ori}}({p})
        \right\|_1,                    \\
        \mathcal{R}_{\mathrm{out}} & =
        \mathrm{Dilate}(M, r) \setminus M,
    \end{aligned}
    \label{eq:boundary_leakage}
\end{equation}
where $I_{\mathrm{local}}$ and $I_{\mathrm{ori}}$ are the locally stylized and
original renderings, $M$ is the target mask, and $r=3$ pixels is the dilation
radius; lower values indicate less leakage.

\subsection{Main Results}
We compare DCGS with NeRF-based methods ARF~\cite{zhang2022arf} and
StyleRF~\cite{liu2023stylerf}, and 3DGS-based methods
StyleGaussian~\cite{liu2024stylegaussian}, SGSST~\cite{galerne2025sgsst},
StylizedGS~\cite{zhang2025stylizedgs}, ABC-GS~\cite{liu2025abc} and
Stylos~\cite{liu2025stylos}, using their official implementations. For local
stylization, we compare against ABC-GS~\cite{liu2025abc} and StylizedGS,
both of which support local stylization.

\noindent\textbf{Qualitative Comparison.}
As shown in Figure~\ref{fig:quality-llff}, our method produces faithful stylization while keeping the scene layout stable.
In the first row, several baselines transfer face-like patterns to the flower region, showing a clear semantic mismatch between the style image and the scene content.
DCGS avoids this mismatch and keeps the target structure recognizable.
For the abstract style in the last row, competing methods tend to flatten the scene or weaken depth cues, while our result preserves fine structures such as stairs and walls. 
Overall, these results show that DCGS improves stylization fidelity without sacrificing scene structure.

Figure~\ref{fig:quality-local} compares local stylization. Baselines introduce
boundary artifacts around the edited object and leak style from the selected
statue to its neighbor. By selecting target primitives and freezing non-target
primitives, DCGS confines the edit to the target region and preserves nearby
content. More results are provided in the supplementary material.

\noindent\textbf{Quantitative Comparison.}
Table~\ref{tab:quantitative-comparison} shows that DCGS performs best across all
reported global quality and view-consistency metrics. ArtFID indicates better
style fidelity, while SSIM and DISTS indicate better preservation of scene
structure. DCGS also performs well under both
short-range and long-range view changes. For local stylization,
Table~\ref{tab:local_metrics} shows that DCGS better matches the target style
while preserving non-target regions and reducing style leakage. Together, these
results demonstrate a favorable balance among stylization quality, structural
preservation, cross-view consistency, and local controllability. 

\begin{table}[!t]
    \centering
    \caption{\textbf{Quantitative comparison of local stylization quality.} BG-* represents the background result (non-target), while FG-* represents the foreground result (target). $\uparrow$ indicates higher is better, and $\downarrow$ indicates lower is better.}
    \label{tab:local_metrics}
    \small
    \setlength{\tabcolsep}{4pt}
    \renewcommand{\arraystretch}{0.92}
    \begin{tabular}{l|ccc}
        \toprule
        Metric                                  & ABC-GS & StylizedGS & Ours            \\
        \midrule
        BG-PSNR $\uparrow$                      & 24.440 & 16.884     & \textbf{25.683} \\
        BG-SSIM $\uparrow$                      & 0.8441 & 0.5626     & \textbf{0.8704} \\
        BG-LPIPS $\downarrow$                   & 0.0743 & 0.2676     & \textbf{0.0592} \\
        FG-Gram$({\times}10^{-5})$ $\downarrow$ & 9.13   & 12.98      & \textbf{6.55}   \\
        $E_{\mathrm{leak}}$ $\downarrow$        & 0.0881 & 0.2873     & \textbf{0.0521} \\
        \bottomrule
    \end{tabular}
\end{table}

\noindent\textbf{User Study.}
We conduct a user study with 50 participants, who rate six global and four
local cases on a 5-point Likert scale. Participants view source renderings,
style references, and anonymized results presented in random order. Scores
are averaged across cases for each participant and then across participants.
Table~\ref{tab:user-study} shows that DCGS receives the highest mean scores
across all criteria. These ratings indicate favorable perceived stylization
quality, content preservation, and consistency in both global and local settings.

\begin{table*}[t]
    \centering
    \caption{\textbf{User study mean scores} (higher is better). Consistency refers to cross-view consistency for global stylization and background consistency for local stylization.}
    \label{tab:user-study}
    \footnotesize
    \setlength{\tabcolsep}{4pt}
    \begin{tabular*}{\textwidth}{@{}l@{\extracolsep{\fill}}ccccccc@{}}
        \toprule
        \multirow{2}{*}{Metric} & \multicolumn{4}{c}{\textbf{Global}} & \multicolumn{3}{c}{\textbf{Local}} \\
        \cmidrule(lr){2-5} \cmidrule(l){6-8}
        & SGSST & StylizedGS & Stylos & \textbf{Ours} & ABC-GS & StylizedGS & \textbf{Ours} \\
        \midrule
        Overall Quality   & 3.37 & 3.24 & 3.15 & \textbf{4.04} & 3.84 & 2.26 & \textbf{4.15} \\
        Style Matching    & 3.95 & 3.29 & 3.36 & \textbf{4.12} & 4.36 & 2.76 & \textbf{4.42} \\
        Content Structure & 2.97 & 3.50 & 3.18 & \textbf{4.26} & 3.85 & 2.29 & \textbf{4.06} \\
        Consistency       & 3.16 & 3.33 & 3.08 & \textbf{4.08} & 4.56 & 3.41 & \textbf{4.60} \\
        \bottomrule
    \end{tabular*}
\end{table*}

\subsection{Ablation Studies}

\begin{figure*}[t]
    \centering
    \includegraphics[width=0.88\linewidth]{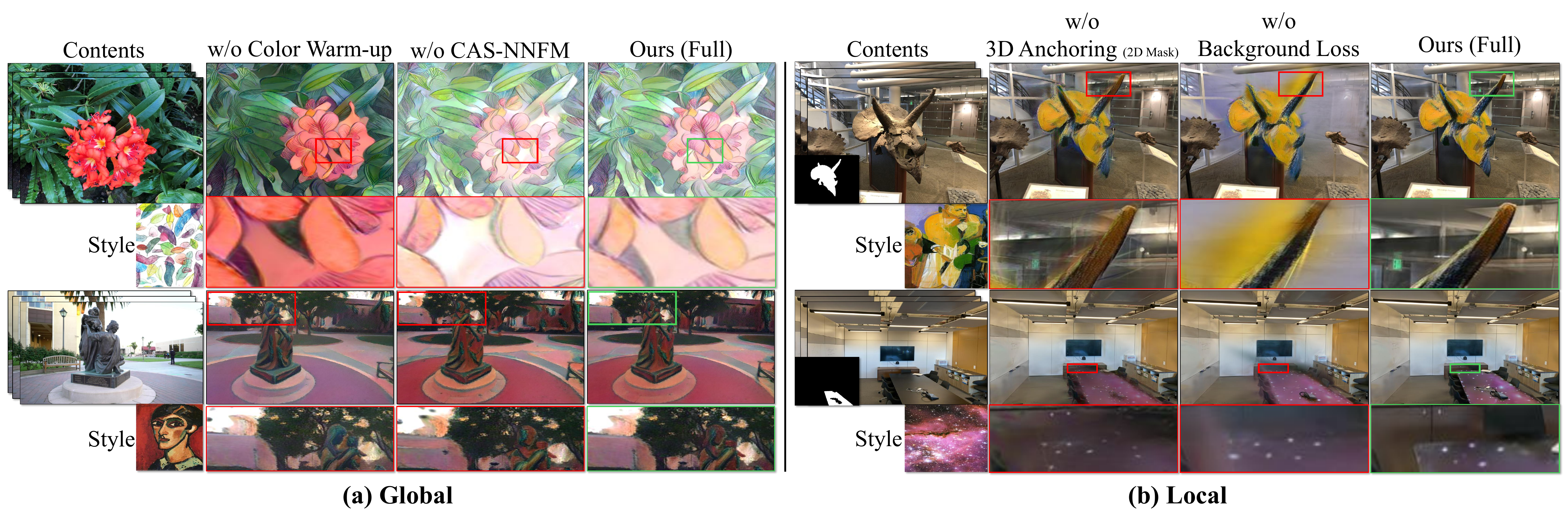}
    \caption{\textbf{Ablation study on our proposed components.} \textbf{(a)} Effects of Color Warm-up and CAS-NNFM in global stylization. \textbf{(b)} Effects of 3D Anchoring and the background consistency loss in local stylization. Colored boxes indicate enlarged regions.}
    \label{fig:ab-compo}
\end{figure*}

\begin{table}[t]
    \centering
    \caption{\textbf{Quantitative ablation results.} 50 global and 30 local cases, with local cases separate from those in the main comparison.}
    \label{tab:ablation_global_local}
    \footnotesize
    \setlength{\tabcolsep}{3pt}
    \renewcommand{\arraystretch}{1.0}
    \resizebox{1.0\linewidth}{!}{%
    \begin{tabular}{lcccc}
        \toprule
        \multicolumn{5}{c}{\textbf{Global}}                                                                                                   \\
        \midrule
        Configuration                                               & Full            & w/o SAGR         & w/o Color Warm-up   & w/o CAS-NNFM \\
        \midrule
        SSIM $\uparrow$                                             & \textbf{0.5791} & 0.4586           & 0.5461              & 0.4458       \\
        ArtFID $\downarrow$                                         & \textbf{35.184} & 35.673           & 36.528              & 38.472       \\
        \midrule
        \multicolumn{5}{c}{\textbf{Local}}                                                                                                    \\
        \midrule
        \multicolumn{2}{l}{Configuration}                           & Full            & w/o 3D Anchoring & w/o Background Consistency Loss    \\
        \midrule
        \multicolumn{2}{l}{BG-SSIM $\uparrow$}                      & \textbf{0.8217} & 0.8067           & 0.7624                             \\
        \multicolumn{2}{l}{FG-Gram$({\times}10^{-5})$ $\downarrow$} & 9.48            & 9.53             & \textbf{9.32}                      \\
        \multicolumn{2}{l}{$E_{\mathrm{leak}}$ $\downarrow$}        & \textbf{0.0542} & 0.0736           & 0.1417                             \\
        \bottomrule
    \end{tabular}}
\end{table}

\begin{figure}[t]
    \centering
    \includegraphics[width=1.0\linewidth]{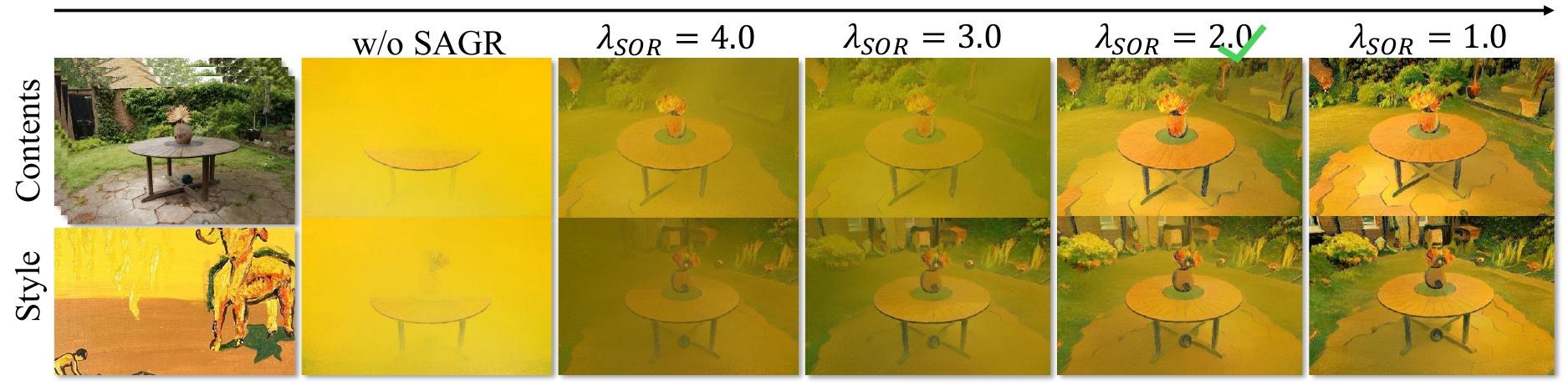}
    \caption{\textbf{Ablation study on Scale-Aware Geometry Refinement (SAGR).} We vary the threshold parameter $\lambda_{\mathrm{SOR}}$ and set $\lambda_{\mathrm{SOR}}=2.0$ by default, which balances floater removal and structure preservation. \textbf{(Please zoom in for a better view.)}}
    \label{fig:ab-geo}
\end{figure}

Table~\ref{tab:ablation_global_local} evaluates how each component affects
stylization coherence and structural preservation in global transfer, as well
as target-region stylization and background preservation in local stylization.
The global results show that SAGR, Color Warm-up, and CAS-NNFM provide
complementary benefits for structural stability, color initialization, and
context-compatible style transfer. In local stylization, 3D Anchoring and the
background consistency loss improve non-target preservation and leakage control while
maintaining comparable target-style matching.
Qualitatively, Figure~\ref{fig:ab-compo} (a) shows that Color Warm-up stabilizes
palette adaptation, while CAS-NNFM prevents context-incompatible textures and
blurred boundaries. In Figure~\ref{fig:ab-compo} (b), 2D masks alone cause errors
around thin structures, whereas removing the background consistency loss allows style to
leak into non-target regions; the full model confines the edit more reliably.

Figure~\ref{fig:ab-geo} shows that insufficient SAGR pruning leaves a visible
floater veil.
Reducing $\lambda_{\mathrm{SOR}}$ strengthens pruning and can suppress residual
floater artifacts. However, excessive pruning can remove Gaussians that
contribute to valid scene structures.
We therefore use $\lambda_{\mathrm{SOR}}=2.0$ to balance floater removal and scene preservation.
The supplementary material analyzes robustness to isolated mask propagation
errors during local stylization.

\section{Conclusion}
In this paper, we present DCGS, a diffusion-prior-guided framework for global
and local 3DGS stylization. Its core designs directly address three limitations
of existing methods: SAGR removes broad, low-opacity Gaussians that can produce
visible floater artifacts during stylization; 3D Semantic Anchoring improves
local control by labeling editable primitives through depth-aware multi-view voting; and CAS-NNFM reduces semantic leakage and
context-incompatible style matches while improving matching efficiency through
sparse anchor sampling. Extensive experiments demonstrate that DCGS
achieves better stylization quality and clearer local boundaries than the
compared methods. 

\noindent\textbf{Limitations and future work.}
Propagated mask errors on large or structurally complex targets can cause
incomplete local stylization or boundary leakage. Future work will improve
mask propagation and uncertainty-aware 3D fusion.

\section{Acknowledgments}
This work was supported by the Key Program of the Natural Science 
Foundation of Hunan Province (Grant No. 2026JJ30028), the National Natural Science Foundation of
China (Grants No. 62402171 and No. 62472434) 
and the Project of Lushan Laboratory at Yuelushan Center for Industrial Innovation (Grant No. 2026YCII0302).

\bibliography{aaai2027}

@article{gatys2015neural,
  title={A neural algorithm of artistic style},
  author={Gatys, Leon A and Ecker, Alexander S and Bethge, Matthias},
  journal={arXiv preprint arXiv:1508.06576},
  year={2015}
}

@inproceedings{huang2017arbitrary,
  title={Arbitrary style transfer in real-time with adaptive instance normalization},
  author={Huang, Xun and Belongie, Serge},
  booktitle={2017 IEEE international conference on computer vision (ICCV)},
  pages={1510--1519},
  year={2017},
  organization={IEEE}
}

@article{li2017universal,
  title={Universal style transfer via feature transforms},
  author={Li, Yijun and Fang, Chen and Yang, Jimei and Wang, Zhaowen and Lu, Xin and Yang, Ming-Hsuan},
  journal={Advances in neural information processing systems},
  volume={30},
  year={2017}
}

@article{deng2023z,
  title={Z*: Zero-shot Style Transfer via Attention Rearrangement},
  author={Deng, Yingying and He, Xiangyu and Tang, Fan and Dong, Weiming},
  journal={arXiv preprint arXiv:2311.16491},
  year={2023}
}

@inproceedings{chung2024style,
  title={Style injection in diffusion: A training-free approach for adapting large-scale diffusion models for style transfer},
  author={Chung, Jiwoo and Hyun, Sangeek and Heo, Jae-Pil},
  booktitle={2024 IEEE/CVF Conference on Computer Vision and Pattern Recognition (CVPR)},
  pages={8795--8805},
  year={2024},
  organization={IEEE}
}

@article{kerbl20233d,
  title={3d gaussian splatting for real-time radiance field rendering.},
  author={Kerbl, Bernhard and Kopanas, Georgios and Leimk{\"u}hler, Thomas and Drettakis, George and others},
  journal={ACM Trans. Graph.},
  volume={42},
  number={4},
  pages={139--1},
  year={2023}
}

@inproceedings{huang2021learning,
  title={Learning to stylize novel views},
  author={Huang, Hsin-Ping and Tseng, Hung-Yu and Saini, Saurabh and Singh, Maneesh and Yang, Ming-Hsuan},
  booktitle={2021 IEEE/CVF International Conference on Computer Vision (ICCV)},
  pages={13849--13858},
  year={2021},
  organization={IEEE}
}

@inproceedings{yin20213dstylenet,
  title={3dstylenet: Creating 3d shapes with geometric and texture style variations},
  author={Yin, Kangxue and Gao, Jun and Shugrina, Maria and Khamis, Sameh and Fidler, Sanja},
  booktitle={2021 IEEE/CVF International Conference on Computer Vision (ICCV)},
  pages={12436--12445},
  year={2021},
  organization={IEEE}
}

@article{mildenhall2021nerf,
  title={Nerf: Representing scenes as neural radiance fields for view synthesis},
  author={Mildenhall, Ben and Srinivasan, Pratul P and Tancik, Matthew and Barron, Jonathan T and Ramamoorthi, Ravi and Ng, Ren},
  journal={Communications of the ACM},
  volume={65},
  number={1},
  pages={99--106},
  year={2021},
  publisher={ACM New York, NY, USA}
}

@inproceedings{zhang2022arf,
  title={Arf: Artistic radiance fields},
  author={Zhang, Kai and Kolkin, Nick and Bi, Sai and Luan, Fujun and Xu, Zexiang and Shechtman, Eli and Snavely, Noah},
  booktitle={European conference on computer vision},
  pages={717--733},
  year={2022},
  organization={Springer}
}

@inproceedings{zhang2023ref,
  title={Ref-npr: Reference-based non-photorealistic radiance fields for controllable scene stylization},
  author={Zhang, Yuechen and He, Zexin and Xing, Jinbo and Yao, Xufeng and Jia, Jiaya},
  booktitle={2023 IEEE/CVF Conference on Computer Vision and Pattern Recognition (CVPR)},
  pages={4242--4251},
  year={2023},
  organization={IEEE}
}

@inproceedings{galerne2025sgsst,
  title={Sgsst: Scaling gaussian splatting style transfer},
  author={Galerne, Bruno and Wang, Jianling and Raad, Lara and Morel, Jean-Michel},
  booktitle={2025 IEEE/CVF Conference on Computer Vision and Pattern Recognition (CVPR)},
  pages={26535--26544},
  year={2025},
  organization={IEEE}
}

@incollection{liu2024stylegaussian,
  title={Stylegaussian: Instant 3d style transfer with gaussian splatting},
  author={Liu, Kunhao and Zhan, Fangneng and Xu, Muyu and Theobalt, Christian and Shao, Ling and Lu, Shijian},
  booktitle={SIGGRAPH Asia 2024 Technical Communications},
  pages={1--4},
  year={2024}
}

@inproceedings{fang2025a3gs,
  title={A3GS: Arbitrary Artistic Style into Arbitrary 3D Gaussian Splatting},
  author={Fang, Zhiyuan and Xie, Rengan and Jin, Xuancheng and Ye, Qi and Chen, Wei and Zheng, Wenting and Wang, Rui and Huo, Yuchi},
  booktitle={Proceedings of the IEEE/CVF International Conference on Computer Vision},
  pages={17751--17760},
  year={2025}
}

@inproceedings{lin2025multi,
  title={Multi-stylegs: Stylized gaussian splatting with multiple styles},
  author={Lin, Yangkai and Lei, Jiabao and Jia, Kui},
  booktitle={Proceedings of the AAAI Conference on Artificial Intelligence},
  volume={39},
  number={5},
  pages={5289--5297},
  year={2025}
}

@article{zhang2025stylizedgs,
  title={Stylizedgs: Controllable stylization for 3d gaussian splatting},
  author={Zhang, Dingxi and Yuan, Yu-Jie and Chen, Zhuoxun and Zhang, Fang-Lue and He, Zhenliang and Shan, Shiguang and Gao, Lin},
  journal={IEEE Transactions on Pattern Analysis and Machine Intelligence},
  year={2025},
  publisher={IEEE}
}

@inproceedings{zhou2025attention,
  title={Attention distillation: A unified approach to visual characteristics transfer},
  author={Zhou, Yang and Gao, Xu and Chen, Zichong and Huang, Hui},
  booktitle={2025 IEEE/CVF Conference on Computer Vision and Pattern Recognition (CVPR)},
  pages={18270--18280},
  year={2025},
  organization={IEEE}
}

@inproceedings{chiang2022stylizing,
  title={Stylizing 3d scene via implicit representation and hypernetwork},
  author={Chiang, Pei-Ze and Tsai, Meng-Shiun and Tseng, Hung-Yu and Lai, Wei-Sheng and Chiu, Wei-Chen},
  booktitle={2022 IEEE/CVF Winter Conference on Applications of Computer Vision (WACV)},
  pages={215--224},
  year={2022},
  organization={IEEE}
}

@inproceedings{huang2022stylizednerf,
  title={Stylizednerf: consistent 3d scene stylization as stylized nerf via 2d-3d mutual learning},
  author={Huang, Yi-Hua and He, Yue and Yuan, Yu-Jie and Lai, Yu-Kun and Gao, Lin},
  booktitle={2022 IEEE/CVF Conference on Computer Vision and Pattern Recognition (CVPR)},
  pages={18321--18331},
  year={2022},
  organization={IEEE}
}

@article{tang2023emergent,
  title={Emergent correspondence from image diffusion},
  author={Tang, Luming and Jia, Menglin and Wang, Qianqian and Phoo, Cheng Perng and Hariharan, Bharath},
  journal={Advances in neural information processing systems},
  volume={36},
  pages={1363--1389},
  year={2023}
}

@inproceedings{xu2026ssgaussian,
  title={SSGaussian: Semantic-Aware and Structure-Preserving 3D Style Transfer},
  author={Xu, Jimin and Qin, Bosheng and Jin, Tao and Zhao, Zhou and Ye, Zhenhui and Yu, Jun and Wu, Fei},
  booktitle={2026 IEEE International Conference on Multimedia and Expo (ICME)},
  pages={1--6},
  year={2026},
  organization={IEEE}
}

@inproceedings{ye2024gaussian,
  title={Gaussian grouping: Segment and edit anything in 3d scenes},
  author={Ye, Mingqiao and Danelljan, Martin and Yu, Fisher and Ke, Lei},
  booktitle={European conference on computer vision},
  pages={162--179},
  year={2024},
  organization={Springer}
}

@article{mildenhall2019local,
  title={Local light field fusion: Practical view synthesis with prescriptive sampling guidelines},
  author={Mildenhall, Ben and Srinivasan, Pratul P and Ortiz-Cayon, Rodrigo and Kalantari, Nima Khademi and Ramamoorthi, Ravi and Ng, Ren and Kar, Abhishek},
  journal={ACM Transactions on Graphics (ToG)},
  volume={38},
  number={4},
  pages={1--14},
  year={2019},
  publisher={ACM New York, NY, USA}
}

@article{knapitsch2017tanks,
  title={Tanks and temples: Benchmarking large-scale scene reconstruction},
  author={Knapitsch, Arno and Park, Jaesik and Zhou, Qian-Yi and Koltun, Vladlen},
  journal={ACM Transactions on Graphics (ToG)},
  volume={36},
  number={4},
  pages={1--13},
  year={2017},
  publisher={ACM New York, NY, USA}
}

@inproceedings{barron2022mip,
  title={Mip-nerf 360: Unbounded anti-aliased neural radiance fields},
  author={Barron, Jonathan T and Mildenhall, Ben and Verbin, Dor and Srinivasan, Pratul P and Hedman, Peter},
  booktitle={Proceedings of the IEEE/CVF conference on computer vision and pattern recognition},
  pages={5470--5479},
  year={2022}
}

@inproceedings{rombach2022high,
  title={High-resolution image synthesis with latent diffusion models},
  author={Rombach, Robin and Blattmann, Andreas and Lorenz, Dominik and Esser, Patrick and Ommer, Bj{\"o}rn},
  booktitle={Proceedings of the IEEE/CVF conference on computer vision and pattern recognition},
  pages={10684--10695},
  year={2022}
}

@inproceedings{liu2023stylerf,
  title={Stylerf: Zero-shot 3d style transfer of neural radiance fields},
  author={Liu, Kunhao and Zhan, Fangneng and Chen, Yiwen and Zhang, Jiahui and Yu, Yingchen and El Saddik, Abdulmotaleb and Lu, Shijian and Xing, Eric P},
  booktitle={Proceedings of the IEEE/CVF conference on computer vision and pattern recognition},
  pages={8338--8348},
  year={2023}
}

@inproceedings{kato2018neural,
  title={Neural 3d mesh renderer},
  author={Kato, Hiroharu and Ushiku, Yoshitaka and Harada, Tatsuya},
  booktitle={2018 IEEE/CVF Conference on Computer Vision and Pattern Recognition},
  pages={3907--3916},
  year={2018},
  organization={Ieee}
}

@inproceedings{michel2022text2mesh,
  title={Text2mesh: Text-driven neural stylization for meshes},
  author={Michel, Oscar and Bar-On, Roi and Liu, Richard and Benaim, Sagie and Hanocka, Rana},
  booktitle={2022 IEEE/CVF Conference on Computer Vision and Pattern Recognition (CVPR)},
  pages={13482--13492},
  year={2022},
  organization={IEEE}
}

@inproceedings{cao2020psnet,
  title={Psnet: A style transfer network for point cloud stylization on geometry and color},
  author={Cao, Xu and Wang, Weimin and Nagao, Katashi and Nakamura, Ryosuke},
  booktitle={2020 IEEE Winter Conference on Applications of Computer Vision (WACV)},
  pages={3326--3334},
  year={2020},
  organization={IEEE}
}

@inproceedings{wright2022artfid,
  title={Artfid: Quantitative evaluation of neural style transfer},
  author={Wright, Matthias and Ommer, Bj{\"o}rn},
  booktitle={DAGM German Conference on Pattern Recognition},
  pages={560--576},
  year={2022},
  organization={Springer}
}

@article{wang2004image,
  title={Image quality assessment: from error visibility to structural similarity},
  author={Wang, Zhou and Bovik, Alan C and Sheikh, Hamid R and Simoncelli, Eero P},
  journal={IEEE transactions on image processing},
  volume={13},
  number={4},
  pages={600--612},
  year={2004},
  publisher={IEEE}
}

@article{ding2020image,
  title={Image quality assessment: Unifying structure and texture similarity},
  author={Ding, Keyan and Ma, Kede and Wang, Shiqi and Simoncelli, Eero P},
  journal={IEEE transactions on pattern analysis and machine intelligence},
  volume={44},
  number={5},
  pages={2567--2581},
  year={2020},
  publisher={IEEE}
}

@inproceedings{liu2025abc,
  title={ABC-GS: Alignment-based controllable style transfer for 3D Gaussian splatting},
  author={Liu, Wenjie and Liu, Zhongliang and Yang, Xiaoyan and Sha, Man and Li, Yang},
  booktitle={2025 IEEE International Conference on Multimedia and Expo (ICME)},
  pages={1--6},
  year={2025},
  organization={IEEE}
}

@inproceedings{zhang2018unreasonable,
  title={The unreasonable effectiveness of deep features as a perceptual metric},
  author={Zhang, Richard and Isola, Phillip and Efros, Alexei A and Shechtman, Eli and Wang, Oliver},
  booktitle={2018 IEEE/CVF conference on computer vision and pattern recognition},
  pages={586--595},
  year={2018},
  organization={IEEE}
}

@article{simonyan2014very,
  title={Very deep convolutional networks for large-scale image recognition},
  author={Simonyan, Karen and Zisserman, Andrew},
  journal={arXiv preprint arXiv:1409.1556},
  year={2014}
}

@inproceedings{zhang2025training,
  title={Training-free Fourier phase diffusion for style transfer},
  author={Zhang, Siyuan and Ma, Wei and Liu, Libin and Li, Zheng and Zha, Hongbin},
  booktitle={Proceedings of the Thirty-Fourth International Joint Conference on Artificial Intelligence},
  pages={2386--2394},
  year={2025}
}

@inproceedings{fang2025efficient,
  title={Efficient Hi-Fi Style Transfer via Statistical Attention and Modulation.},
  author={Fang, Zhirui and Li, Yi and Xie, Xin and Li, Chengyan and Guo, Yanqing},
  booktitle={IJCAI},
  pages={982--989},
  year={2025}
}

@article{ravi2024sam,
  title={Sam 2: Segment anything in images and videos},
  author={Ravi, Nikhila and Gabeur, Valentin and Hu, Yuan-Ting and Hu, Ronghang and Ryali, Chaitanya and Ma, Tengyu and Khedr, Haitham and R{\"a}dle, Roman and Rolland, Chloe and Gustafson, Laura and others},
  journal={arXiv preprint arXiv:2408.00714},
  year={2024}
}

@inproceedings{haque2023instruct,
  title={Instruct-nerf2nerf: Editing 3d scenes with instructions},
  author={Haque, Ayaan and Tancik, Matthew and Efros, Alexei A and Holynski, Aleksander and Kanazawa, Angjoo},
  booktitle={Proceedings of the IEEE/CVF international conference on computer vision},
  pages={19740--19750},
  year={2023}
}

@article{liu2025stylos,
  title={Stylos: Multi-View 3D Stylization with Single-Forward Gaussian Splatting},
  author={Liu, Hanzhou and Huang, Jia and Lu, Mi and Saripalli, Srikanth and Jiang, Peng},
  journal={arXiv preprint arXiv:2509.26455},
  year={2025}
}

@article{he2026stylegallery,
  title={StyleGallery: Training-free and Semantic-aware Personalized Style Transfer from Arbitrary Image References},
  author={He, Boyu and Ye, Yunfan and Liu, Chang and Wu, Weishang and Liu, Fang and Cai, Zhiping},
  journal={arXiv preprint arXiv:2603.10354},
  year={2026}
}

@article{kolkin2022neural,
  title={Neural neighbor style transfer},
  author={Kolkin, Nicholas and Kucera, Michal and Paris, Sylvain and Sykora, Daniel and Shechtman, Eli and Shakhnarovich, Greg},
  journal={arXiv preprint arXiv:2203.13215},
  year={2022}
}

@article{jain2024stylesplat,
  title={Stylesplat: 3d object style transfer with gaussian splatting},
  author={Jain, Sahil and Kuthiala, Avik and Sethi, Prabhdeep Singh and Saxena, Prakanshul},
  journal={arXiv preprint arXiv:2407.09473},
  year={2024}
}

@inproceedings{zhang2026paint,
  title={Paint-Any-Region: Precise and Training-Free Local Style Transfer Via Diffusion Models},
  author={Zhang, Nianci and He, Boyu},
  booktitle={International Conference on Intelligent Computing},
  pages={592--603},
  year={2026}
}

\clearpage
% !TeX root = ./CameraReady2027.tex
% Apply these settings in both the standalone and camera-ready builds.
\renewcommand{\figurename}{Fig.}
\providecommand{\Description}[1]{}
\setcounter{topnumber}{5}
\setcounter{bottomnumber}{5}
\setcounter{totalnumber}{8}
\setcounter{dbltopnumber}{4}
\renewcommand{\topfraction}{0.95}
\renewcommand{\bottomfraction}{0.85}
\renewcommand{\textfraction}{0.05}
\renewcommand{\floatpagefraction}{0.75}
\renewcommand{\dbltopfraction}{0.95}
\renewcommand{\dblfloatpagefraction}{0.75}
\setcounter{equation}{0}

% The AAAI style disables section numbering. Restore an
% appendix-style hierarchy here so that supplementary cross-references are
% visible and unambiguous.
\setcounter{secnumdepth}{2}
\setcounter{section}{0}
\renewcommand{\thesection}{\Alph{section}}
\renewcommand{\thesubsection}{\thesection.\arabic{subsection}}
\setcounter{figure}{0}
\renewcommand{\thefigure}{S\arabic{figure}}
\setcounter{table}{0}
\renewcommand{\thetable}{S\arabic{table}}

\section{Overview}
\label{sec:overview}
This supplementary document provides implementation details, additional qualitative results, validation analyses, and the user study questionnaire.
The contents are organized as follows.

\begin{itemize}
    \item Section~\ref{sec:implementation} gives reproducibility details and module
          analyses, including U-Net feature extraction, Scale-Aware Geometry Refinement
          (SAGR), Color Warm-up, 3D Semantic Anchoring, and CAS-NNFM.
    \item Section~\ref{sec:user-study} illustrates the user study questionnaire for global and
          local stylization.
    \item Section~\ref{sec:future-work} discusses limitations and future work.
    \item Section~\ref{sec:additional-results} presents additional qualitative results
          for global stylization, local stylization, extra datasets, and the practical
          workflow, including Tanks \& Temples, Mip-NeRF 360, Instruct-NeRF2NeRF, and Deep
          Blending.
\end{itemize}

\section{Implementation Details}
\label{sec:implementation}

\subsection{U-Net Feature Extraction}
\label{sec:unet-feature-extraction}
We use Stable Diffusion v1.5 as the pretrained diffusion backbone.
All diffusion modules are frozen during stylization.
The content views and the style image are resized to $512 \times 512$ before being encoded by the VAE and processed by the U-Net.
We use an empty text prompt for feature extraction so that the extracted features mainly reflect image structure and appearance rather than text-specific guidance.

We extract intermediate U-Net decoder features by registering forward hooks on
the upsampling blocks and use the feature map from the third U-Net upsampling
block, i.e., \texttt{up\_blocks[2]}, as the diffusion context feature. This
feature map provides a useful trade-off between semantic abstraction and
spatial localization. In our experiments, we run a one-step DDIM forward
process and use the extracted U-Net activations from that timestep. The
extracted content features are cached for each training view, while the style
feature is cached once for each style image. These features remain fixed
throughout Color Warm-up and style optimization, so neither stage performs a
U-Net forward pass inside its iterative optimization loop. For CAS-NNFM, the
cached content feature of the selected training view is spatially aligned with
the current rendering and serves as a fixed context prior; only the rendered
VGG features and RGB colors change during optimization. The cached U-Net
features are used in two places: constructing the color warm-up target and
guiding the anchor search in CAS-NNFM.

\subsection{Hyperparameter analysis}
\begin{figure}[t]
    \centering
    \includegraphics[width=1.0\linewidth]{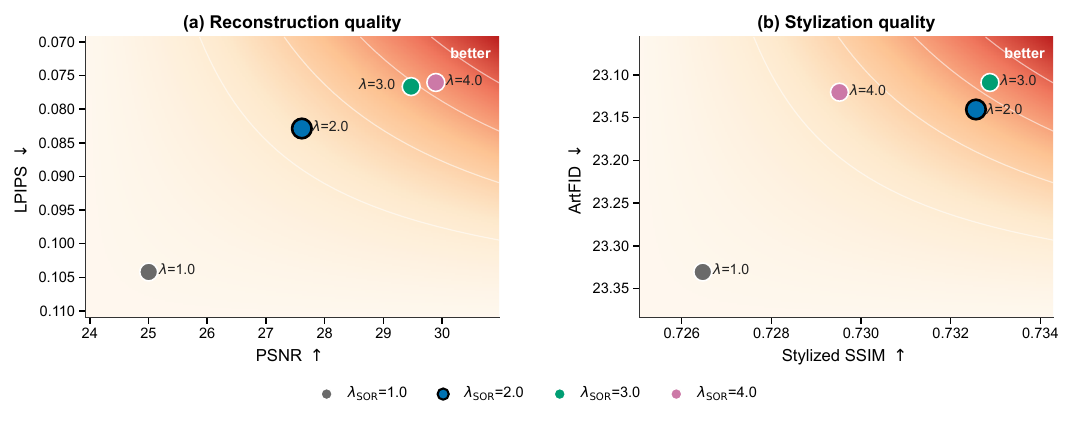}
    \caption{\textbf{Sensitivity analysis of the SAGR pruning tolerance.}
        We evaluate different $\lambda_{\mathrm{SOR}}$ values on 20 cases using reconstruction quality (PSNR/LPIPS) and stylization quality (Stylized SSIM/ArtFID). The upper-right region is preferred because both metrics improve along the indicated axes.}
    \label{fig:sagr-lambda-tradeoff}
\end{figure}

The pruning tolerance $\lambda_{\mathrm{SOR}}$ controls the trade-off between floater removal and structure preservation: 
smaller values produce more aggressive pruning, while larger values retain more primitives. 
Fig.~\ref{fig:sagr-lambda-tradeoff} visualizes this trade-off under reconstruction and stylization
 metrics. All points are evaluated with SAGR enabled. 
 Although the quantitative metrics favor $\lambda_{\mathrm{SOR}}=3.0$, 
 qualitative inspection shows that $\lambda_{\mathrm{SOR}}=2.0$ removes visible floaters more thoroughly while preserving the main scene structure. 
 We therefore use $\lambda_{\mathrm{SOR}}=2.0$ as a trade-off between quantitative performance and qualitative floater removal. For compact scenes with high-quality reconstructions, 
 we recommend increasing the threshold or disabling SAGR; for large-scale, open scenes that are more susceptible to floaters, the default SAGR setting is preferred.

\subsection{Diffusion-Guided Color Warm-up}
\label{sec:color-warmup-details}
\begin{figure}[t]
    \centering
    \includegraphics[width=1.0\linewidth]{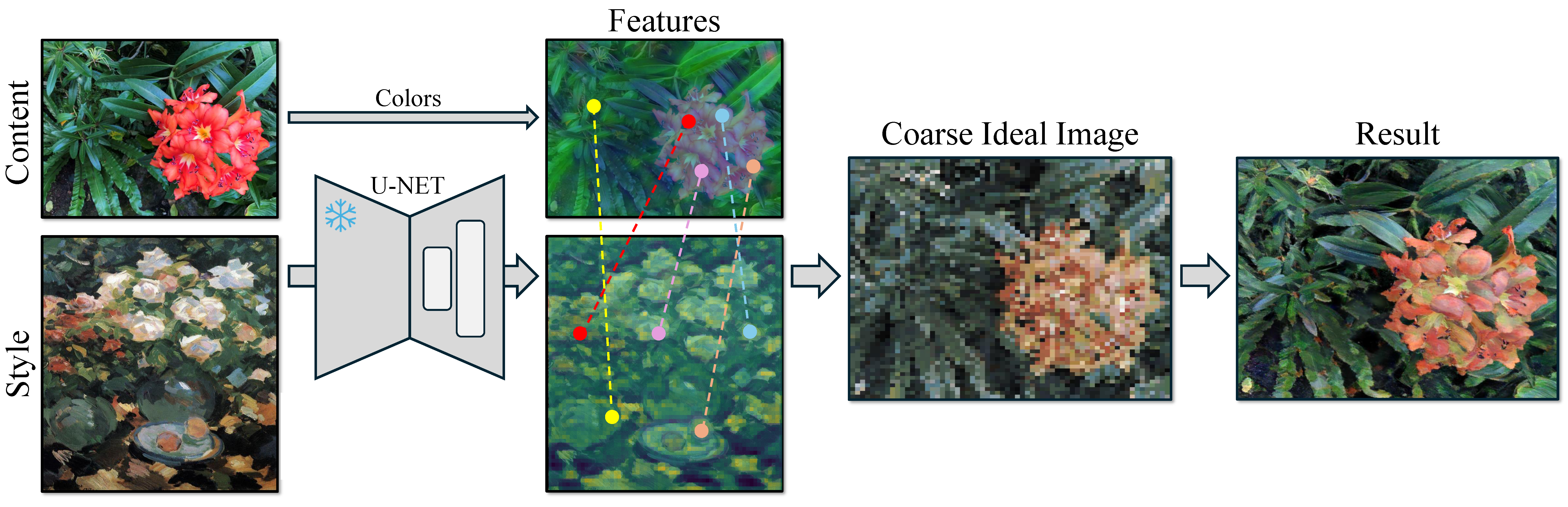}
    \caption{\textbf{Diffusion-guided reference construction for Color Warm-up.}}
    \Description{Illustration of the diffusion-guided color warm-up target, with matched content and style pixels connected by color-coded markers.}
    \label{fig:warm-up}
\end{figure}

Following DIFT, Color Warm-up uses frozen diffusion features to retrieve semantically compatible colors from the style image for each original rendered content view. For a content location $i$ in view $v$ and style location $j$ on the common matching grid, we compute
\begin{equation}
    D_{\mathrm{warm}}(i,j) =
    d_{\cos}(U_{i,v}^c,U_j^s)
    +\lambda_R\|C_{i,v}^c-C_j^s\|_2,
\end{equation}
where $U$ and $C$ denote the cached U-Net feature and RGB color, respectively, and $d_{\cos}$ is cosine distance. The diffusion-feature term is primary with coefficient $1.0$, while RGB color is an auxiliary term weighted by $\lambda_R=0.5$. The best style location is
$j_i^*=\arg\min_j D_{\mathrm{warm}}(i,j)$, and the target color is set to $I_{\mathrm{warm}}(i)=C_{j_i^*}^s$. The resulting coarse target shifts the Gaussian appearance toward the reference palette while preserving scene layout, providing a stable color initialization for subsequent CAS-NNFM refinement, as illustrated in Fig.~\ref{fig:warm-up}.

\begin{algorithm}[t]
    \caption{3D Semantic Anchoring}
    \label{alg:semantic-anchoring}
    \begin{algorithmic}[1]
        \REQUIRE Training views $\mathcal{V}$, 2D propagated masks $\{M_v\}$, Gaussian primitives $\Theta$, foreground threshold $\eta=0.85$
        \ENSURE Editable Gaussian mask $\Omega$
        \STATE Initialize vote tensor $V_i(c)=0$ for each primitive $i$ and class $c \in \{0,1\}$
        \FORALL{view $v \in \mathcal{V}$}
        \STATE Render depth map $D_v$ from the current 3DGS
        \STATE Set a dynamic depth tolerance from foreground depth residuals
        \FORALL{Gaussian primitive $i$ visible in view $v$}
        \STATE Project primitive center to pixel $\mathbf{p}_{i,v}$
        \STATE Compute depth difference $\Delta d_{i,v}$ to $D_v(\mathbf{p}_{i,v})$
        \IF{$i$ passes the depth gate}
        \STATE Compute depth-aware vote weight $w_{i,v}$
        \STATE Add $w_{i,v}$ to class vote $V_i(M_v(\mathbf{p}_{i,v}))$
        \ENDIF
        \ENDFOR
        \ENDFOR
        \STATE Compute foreground probability $P_i=V_i(1)/(V_i(0)+V_i(1)+\epsilon)$
        \STATE Set $\Omega=\{i \mid P_i > \eta\}$
        \STATE Freeze gradients of primitives outside $\Omega$ during local stylization
    \end{algorithmic}
\end{algorithm}

\subsection{3D Semantic Anchoring}
\label{sec:anchoring-details}
For local stylization, we first obtain 2D target masks by propagating user clicks with SAM 2 across training views.
We then lift the propagated masks to a 3D semantic field by depth-aware voting.
A mask value alone is depth-ambiguous because multiple Gaussians along the same camera ray may project to the same pixel.
For each view, we project Gaussian centers into the image plane and reject points outside the camera frustum.
For each projected point, we compare its camera-space depth with the rendered surface depth at the same pixel, and only points that are close to the visible surface are allowed to vote.
The depth tolerance is set dynamically for each view from foreground depth residuals:
\begin{equation}
    \begin{split}
        \tau_{d,v} &= \mathrm{median}(\Delta d_{\mathrm{fg},v}) \\
                   &+ \mathrm{median}\!\left(
                       \left|\Delta d_{\mathrm{fg},v}
                       - \mathrm{median}(\Delta d_{\mathrm{fg},v})\right|
                       \right).
    \end{split}
\end{equation}
The remaining votes are weighted by depth consistency, and are accumulated across all training views.
After normalization, a Gaussian is assigned to the editable foreground if its foreground probability is larger than $\eta=0.85$.
The resulting depth gate suppresses occluded primitives, while $\eta$ controls the precision-recall trade-off of the final editable Gaussian mask.
This binary Gaussian mask is then used to freeze gradients of non-target primitives during local stylization.
The method is most reliable when the target has sufficient visible Gaussian support; small or distant targets represented by few primitives remain difficult to isolate precisely.
Algorithm~\ref{alg:semantic-anchoring} summarizes the complete 3D Semantic Anchoring procedure.

\noindent\textbf{Foreground threshold.}
Since the depth tolerance $\tau_{d,v}$ is computed dynamically for each view, the foreground score $P_i$ is mainly determined by multi-view depth-aware voting.
In practice, most primitives receive confident foreground or background probabilities, and the threshold $\eta$ mainly affects a small number of boundary primitives.
We therefore use a fixed threshold $\eta=0.85$ for all experiments.
This setting provides stable local masks across our tested scenes, while the observed failure cases mainly arise from inaccurate propagated 2D masks rather than the exact threshold choice.
Fig.~\ref{fig:semantic-anchoring-results} visualizes the resulting 3D anchors.

\begin{figure}[t]
    \centering
    \includegraphics[width=1.0\linewidth]{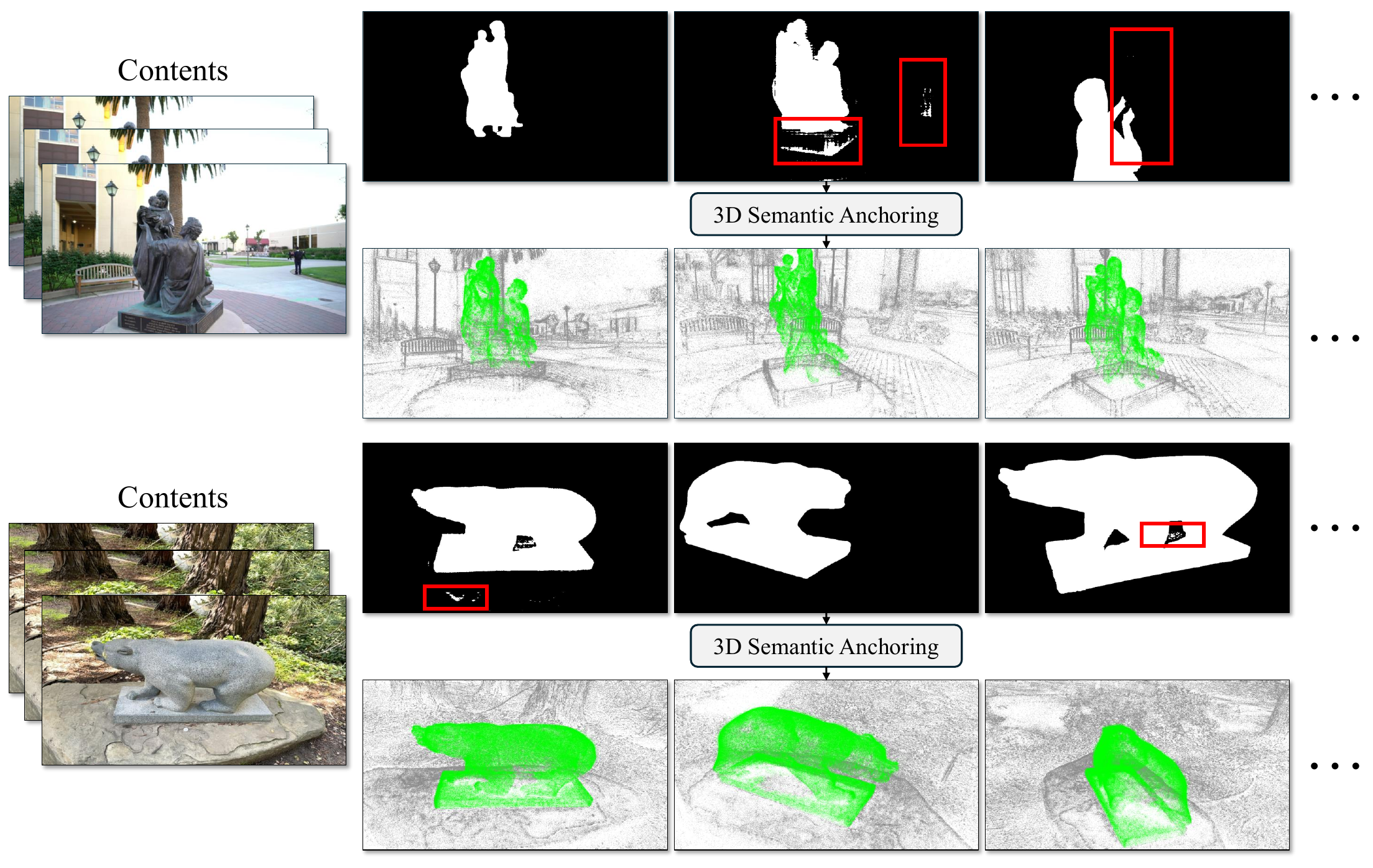}
    \caption{\textbf{Robustness visualization of 3D Anchoring.} Despite errors in some 2D masks, depth-aware multi-view voting recovers a stable target Gaussian set. Red boxes mark mask errors; green and gray points indicate target and non-target Gaussians, respectively.}
    \label{fig:rb-3d}
\end{figure}

\noindent\textbf{Robustness to isolated mask errors.}
In Fig.~\ref{fig:rb-3d}, the red boxes mark missing or spurious masks in individual views.
Depth-aware votes from the other views recover a spatially consistent set of target Gaussians (green) despite these isolated errors.

\begin{figure}[t]
    \centering
    \includegraphics[width=0.9\linewidth]{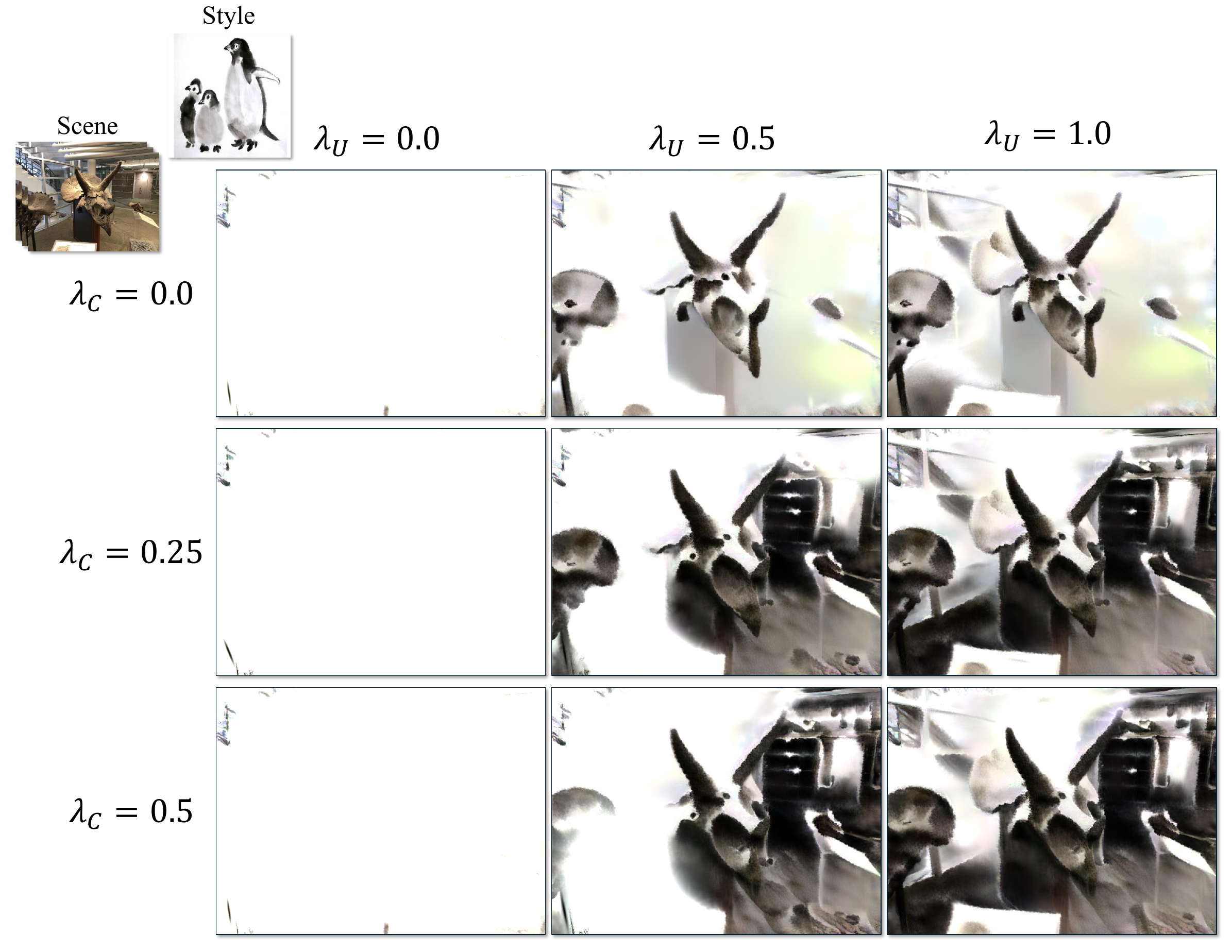}
    \caption{\textbf{Sensitivity to CAS-NNFM guidance weights.}}
    \Description{Ablation examples comparing VGG-only matching with diffusion-context-guided CAS-NNFM using auxiliary color compatibility.}
    \label{fig:g5}
\end{figure}

\begin{table*}[t]
    \centering
    \caption{\textbf{Anchor-sampling ablation.} Mean quantitative results for different numbers of sampled style anchors. Quality metrics are averaged over 20 style--scene pairs; GPU memory is the mean peak allocated memory, reported in GiB.}
    \label{tab:anchor-sampling-metrics}
    \begin{tabular}{lccccc}
        \toprule
        \textbf{Metric}                               & \textbf{1024} & \textbf{2048} & \textbf{4096} & \textbf{8192} & \textbf{Dense} \\
        \midrule
        SSIM $\uparrow$                               & 0.4940        & 0.4962        & 0.4963        & 0.4957        & 0.4946         \\
        Gram Distance $\downarrow$ ($\times 10^{-4}$) & 1.012         & 1.002         & 0.993         & 0.988         & 0.987          \\
        Time $\downarrow$ (min)                       & 0.63          & 0.67          & 0.78          & 0.93          & 1.17           \\
        Mean Peak Allocated GPU Memory $\downarrow$ (GiB) & 6.40      & 6.51          & 6.95          & 7.48          & 8.26           \\
        \bottomrule
    \end{tabular}
\end{table*}

\subsection{CAS-NNFM Analysis}
\label{sec:cas-nnfm-analysis}
\label{sec:weight-sensitivity}
\noindent \textbf{Guidance weights.}
We validate the guidance weights in CAS-NNFM in Fig.~\ref{fig:g5}.
This example uses an abstract ink-wash-like style with large blank regions, where VGG-only matching can incorrectly map many rendered features to visually similar blank style anchors.
Such context-agnostic matches over-whiten the rendering and destroy scene structure.
Adding diffusion-context guidance reduces these context-incompatible matches by encouraging object-level correspondence, while auxiliary color compatibility further favors anchors with compatible monochrome tones.
Diffusion context prevents blank-region collapse, and the auxiliary color cue improves transferred contrast once the correspondence is stable.
We therefore use diffusion context with auxiliary color compatibility in CAS-NNFM, setting $\lambda_U=1.0$ and $\lambda_C=0.25$ by default.

\noindent \textbf{Style-anchor sampling.}
\label{sec:anchor-sampling-analysis}
CAS-NNFM samples style anchors to reduce the cost of feature matching.
We evaluate $K=1024$, $2048$, $4096$, $8192$, and a dense setting that uses all valid VGG feature locations.
For each setting, Table~\ref{tab:anchor-sampling-metrics} reports mean SSIM, Gram distance, optimization time in minutes, and mean peak allocated GPU memory in GiB.
Fewer anchors can miss diverse style patterns, while dense matching is more expensive and typically gives limited additional visual benefit.
Thus, $K=4096$ provides a practical quality-efficiency trade-off under our fixed training protocol.

\section{User Preference Study}
\label{sec:user-study}
\begin{figure}[t]
    \centering
    \includegraphics[width=1.0\linewidth]{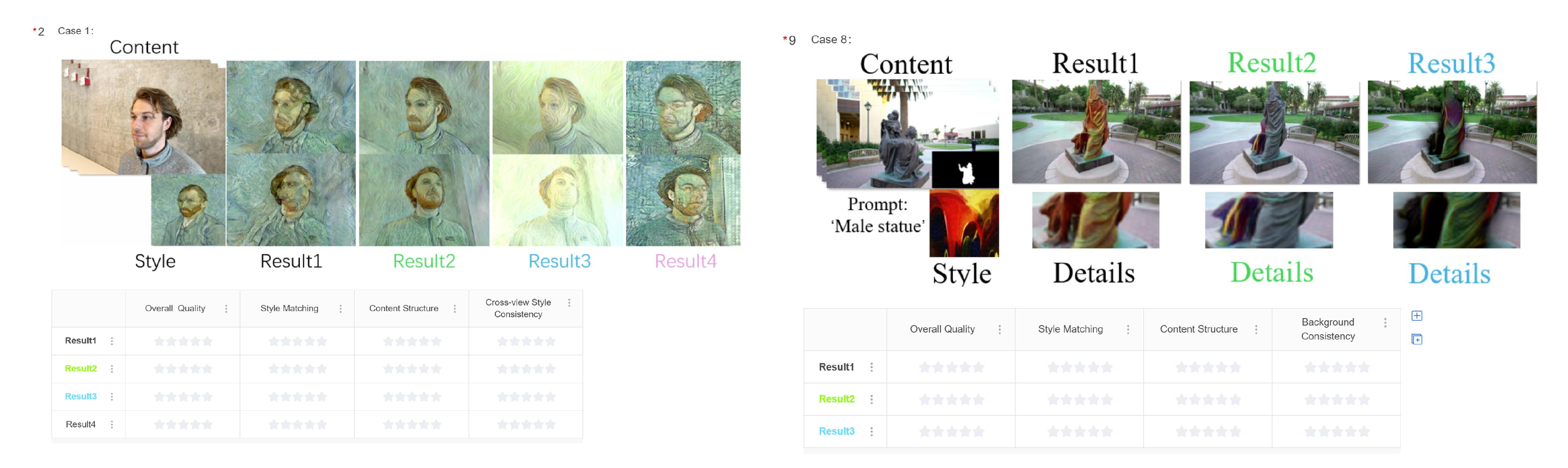}
    \caption{\textbf{User study questionnaire.} Examples for global (left) and local (right) stylization.}
    \label{fig:user-study-question}
\end{figure}

Fig.~\ref{fig:user-study-question} illustrates the questionnaire used in our user study.
Each question presents the source rendering, the reference style, and anonymized results.
Participants rate overall quality, style matching, content structure, and cross-view
consistency (global) or background consistency (local) on a 5-point scale.

\begin{figure}[t]
    \centering
    \includegraphics[width=0.92\linewidth]{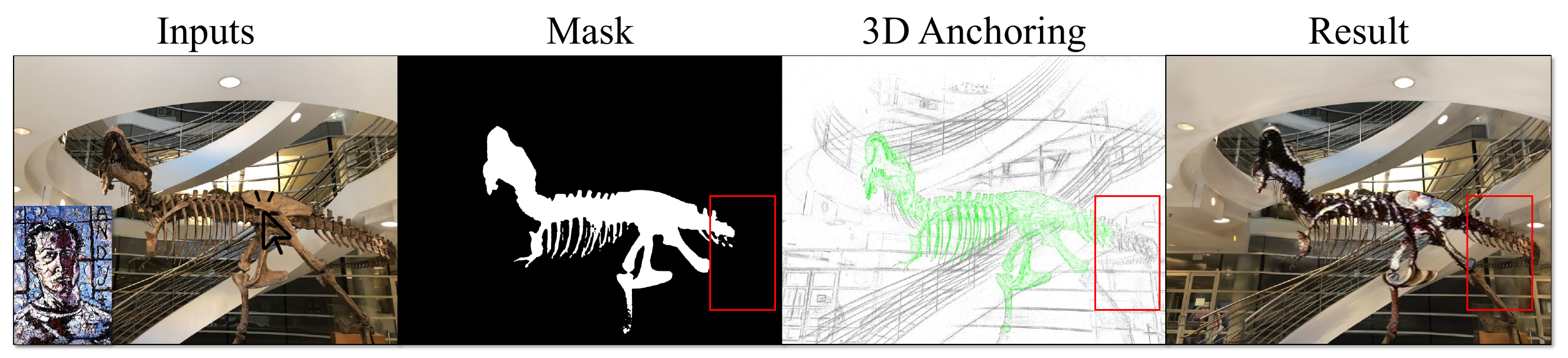}
    \caption{\textbf{Failure case of local stylization on a large, structurally complex target.} Incomplete propagated masks or masks that include nearby background can cause the lifted 3D semantic field to miss target primitives or select inaccurate boundary primitives, resulting in incomplete stylization or residual leakage.}
    \Description{Failure case showing incomplete local stylization and residual leakage caused by imperfect propagated masks on a complex target.}
    \label{fig:failure-case}
\end{figure}

\begin{figure*}[t]
    \centering
    \includegraphics[width=1.0\linewidth]{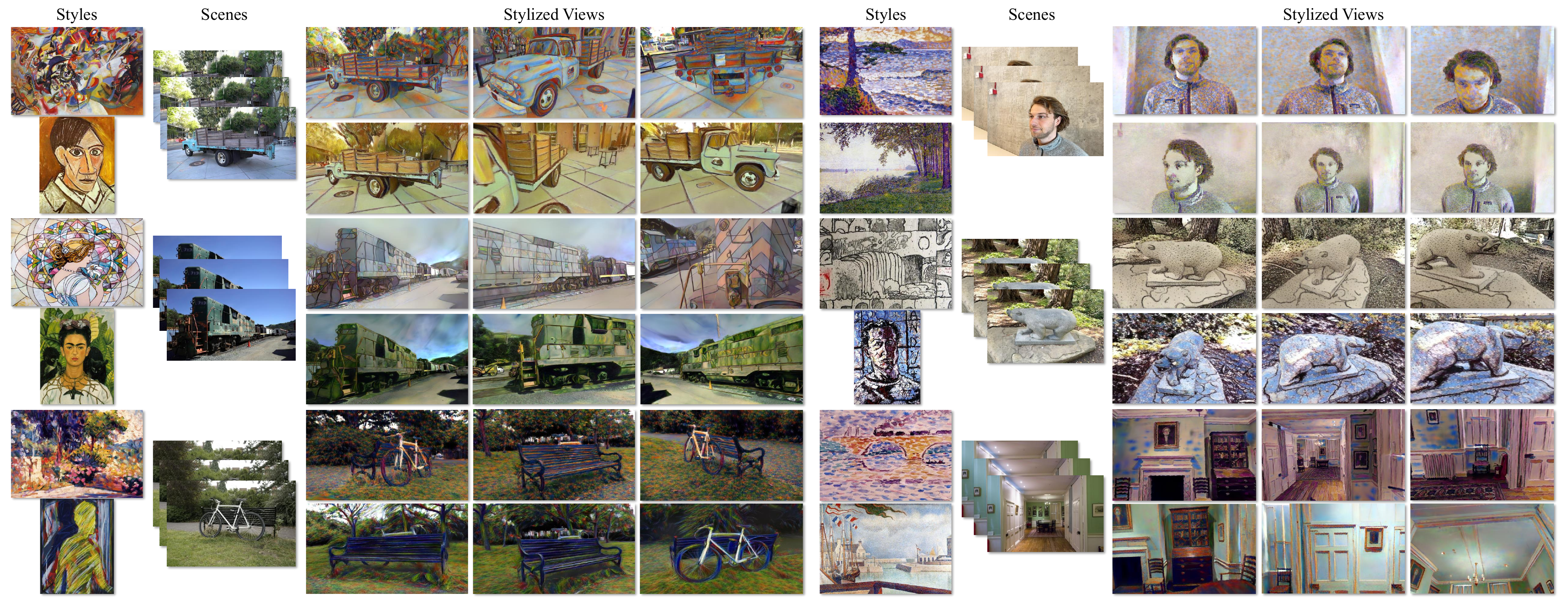}
    \caption{\textbf{More global stylization results.} Our method transfers diverse color palettes and texture patterns while preserving the underlying scene structure and maintaining view-consistent stylization. \textbf{(Please zoom in for details.)}}
    \Description{Additional global stylization examples produced by DCGS across multiple scenes and style references.}
    \label{fig:g1}
\end{figure*}

\begin{figure*}[t]
    \centering
    \includegraphics[width=1.0\linewidth]{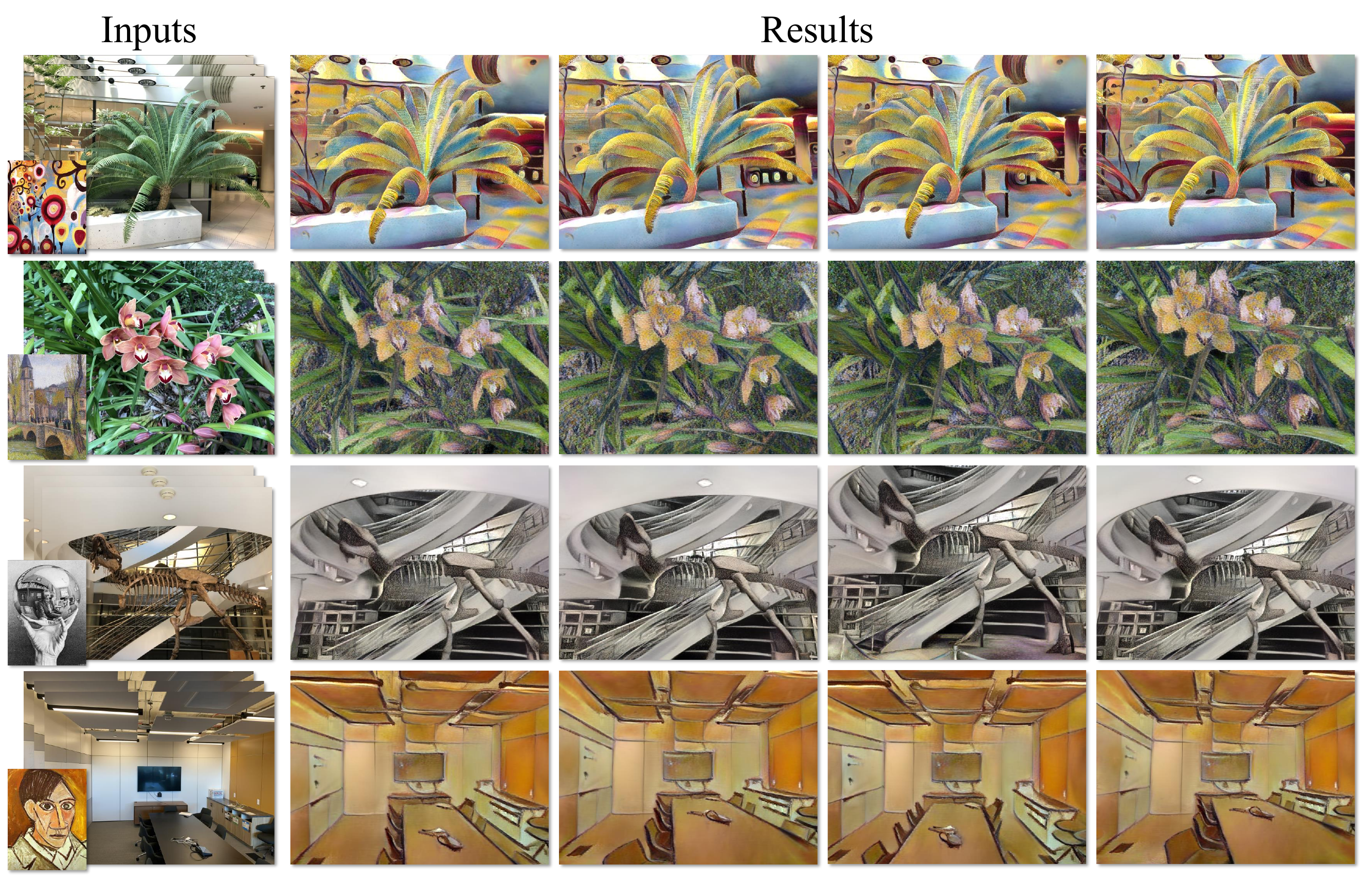}
    \caption{\textbf{More global stylization results.} \textbf{(Please zoom in for details.)}}
    \Description{Additional global stylization examples showing transferred color palettes and texture patterns.}
    \label{fig:g3}
\end{figure*}

\section{Limitations and Future Work}
\label{sec:future-work}
\noindent\textbf{Limitation and failure case.}
DCGS relies on propagated masks for local stylization. As shown in Fig.~\ref{fig:failure-case}, incomplete masks or masks that include nearby background on large or structurally complex targets can cause incomplete stylization or boundary leakage. Improving mask propagation and uncertainty-aware 3D fusion is therefore an important direction for future work.

\noindent\textbf{Future work.}
While DCGS enables controllable global and local 3D Gaussian stylization, the current pipeline still relies on diffusion feature extraction, multi-view semantic voting, and feature matching. Future work will focus on lightweight deployment for interactive and edge-side artistic editing, with lower GPU memory usage, faster inference, and more efficient reuse or distillation of diffusion priors.

\section{Additional Qualitative Results}
\label{sec:additional-results}
\noindent \textbf{Global Stylization.}
Fig.~\ref{fig:g1} and Fig.~\ref{fig:g3} show additional global stylization results across different scenes and style references.
DCGS transfers both color palettes and texture patterns while preserving scene structure and view consistency.

\begin{figure*}[t]
    \centering
    \includegraphics[width=1.0\linewidth]{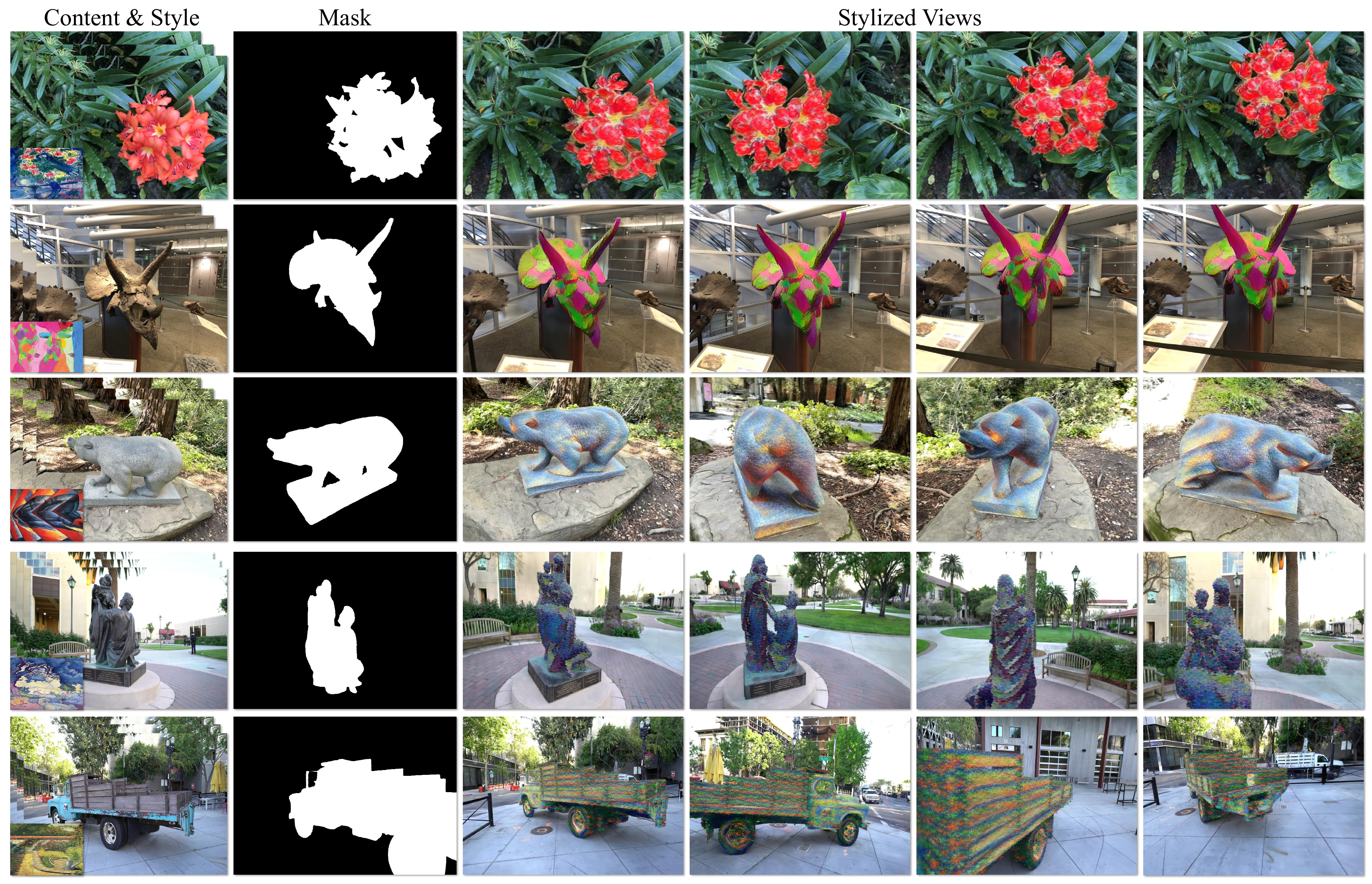}
    \caption{\textbf{More local stylization results.} Our method accurately transfers the reference style to user-specified target regions while preserving the appearance of non-target areas. \textbf{(Please zoom in for details.)}}
    \Description{Local stylization examples showing edited target regions and preserved non-target areas.}
    \label{fig:g2}
\end{figure*}

\noindent \textbf{Local Stylization.}
Fig.~\ref{fig:g2} presents more local stylization results.
DCGS accurately stylizes user-specified regions while preserving non-target areas, producing clean boundaries and coherent edits across viewpoints.

\begin{figure*}[t]
    \centering
    \includegraphics[width=1.0\linewidth]{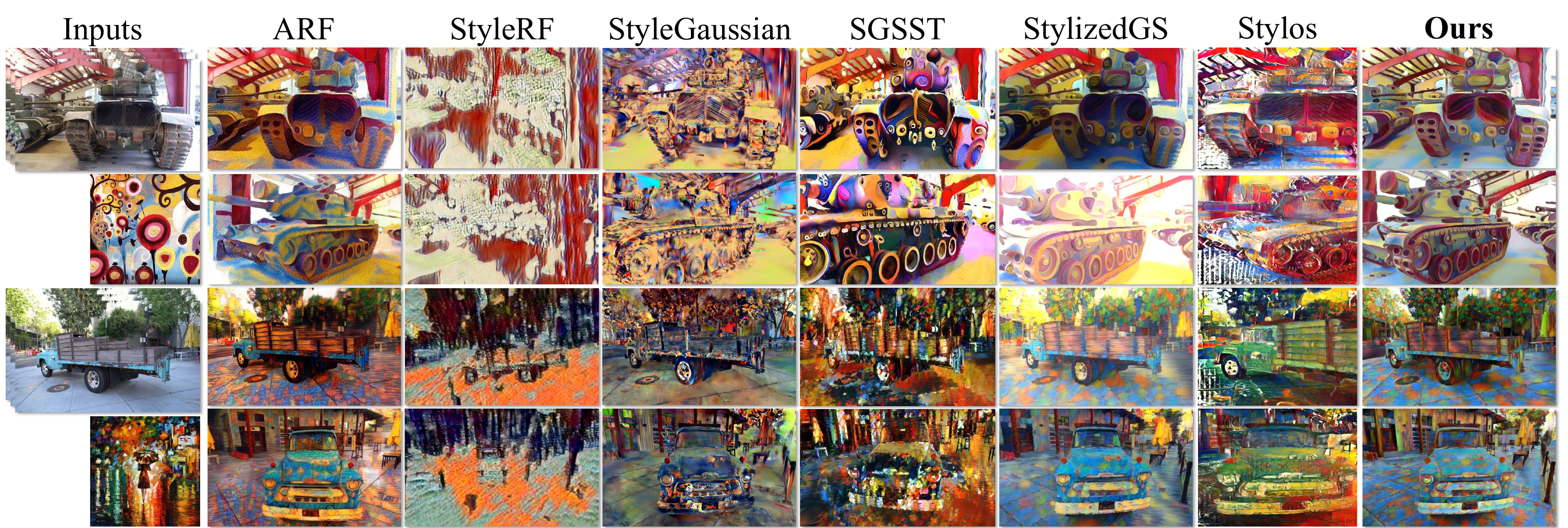}
    \caption{\textbf{Additional stylization results on the Tanks \& Temples dataset.} Our method transfers the reference style while preserving object boundaries and scene geometry. \textbf{(Please zoom in for details.)}}
    \Description{Additional qualitative stylization results on Tanks and Temples scenes.}
    \label{fig:sup-quality-tt}
\end{figure*}

\begin{figure*}[t]
    \centering
    \includegraphics[width=0.95\linewidth]{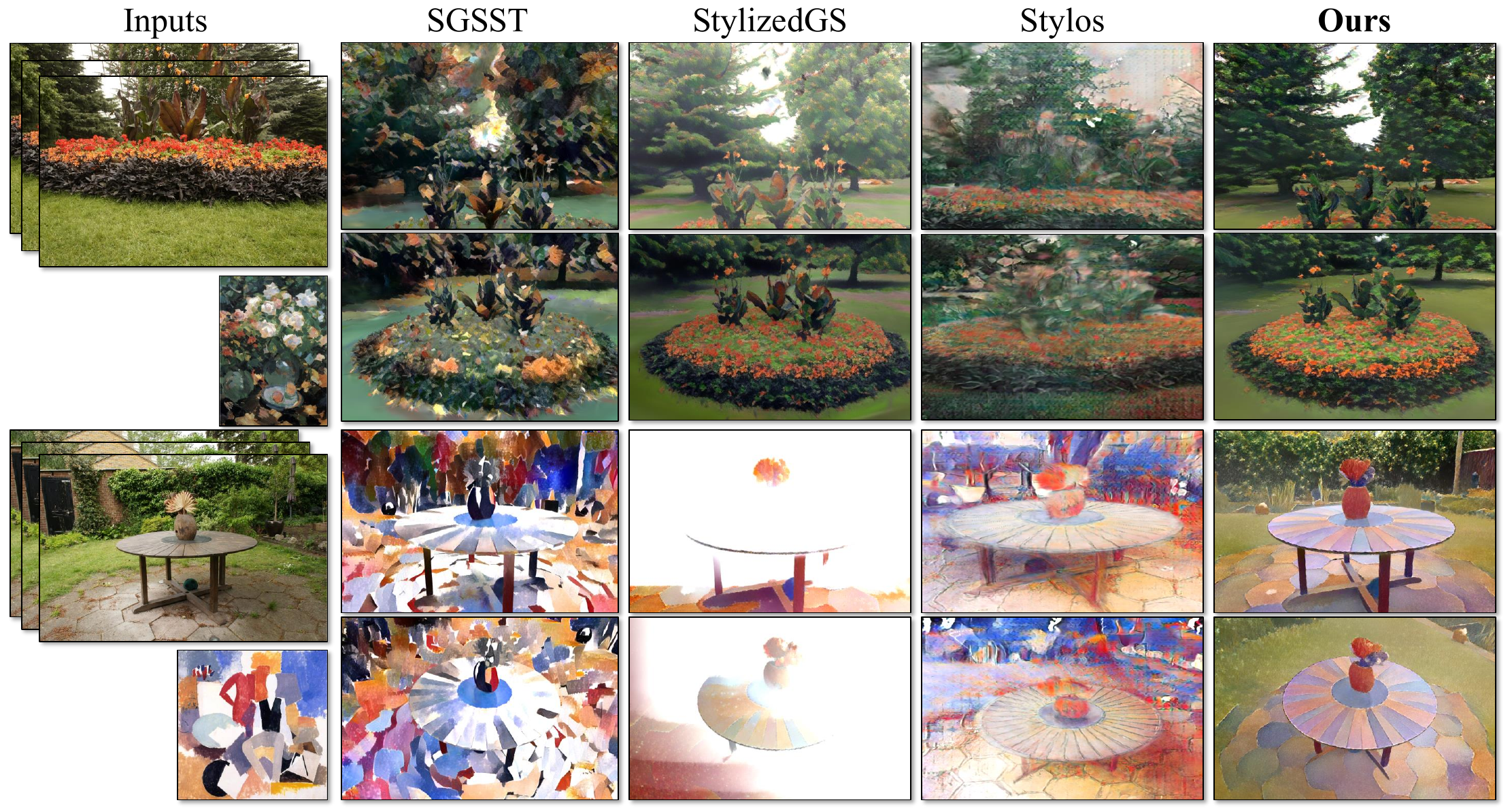}
    \caption{\textbf{Additional stylization results on the Mip-NeRF 360 dataset.} DCGS maintains visible scene details in an unbounded scene while following the reference style. \textbf{(Please zoom in for details.)}}
    \Description{Additional qualitative stylization results on a Mip-NeRF 360 scene.}
    \label{fig:sup-quality-360}
\end{figure*}

\begin{figure*}[t]
    \centering
    \includegraphics[width=0.95\linewidth]{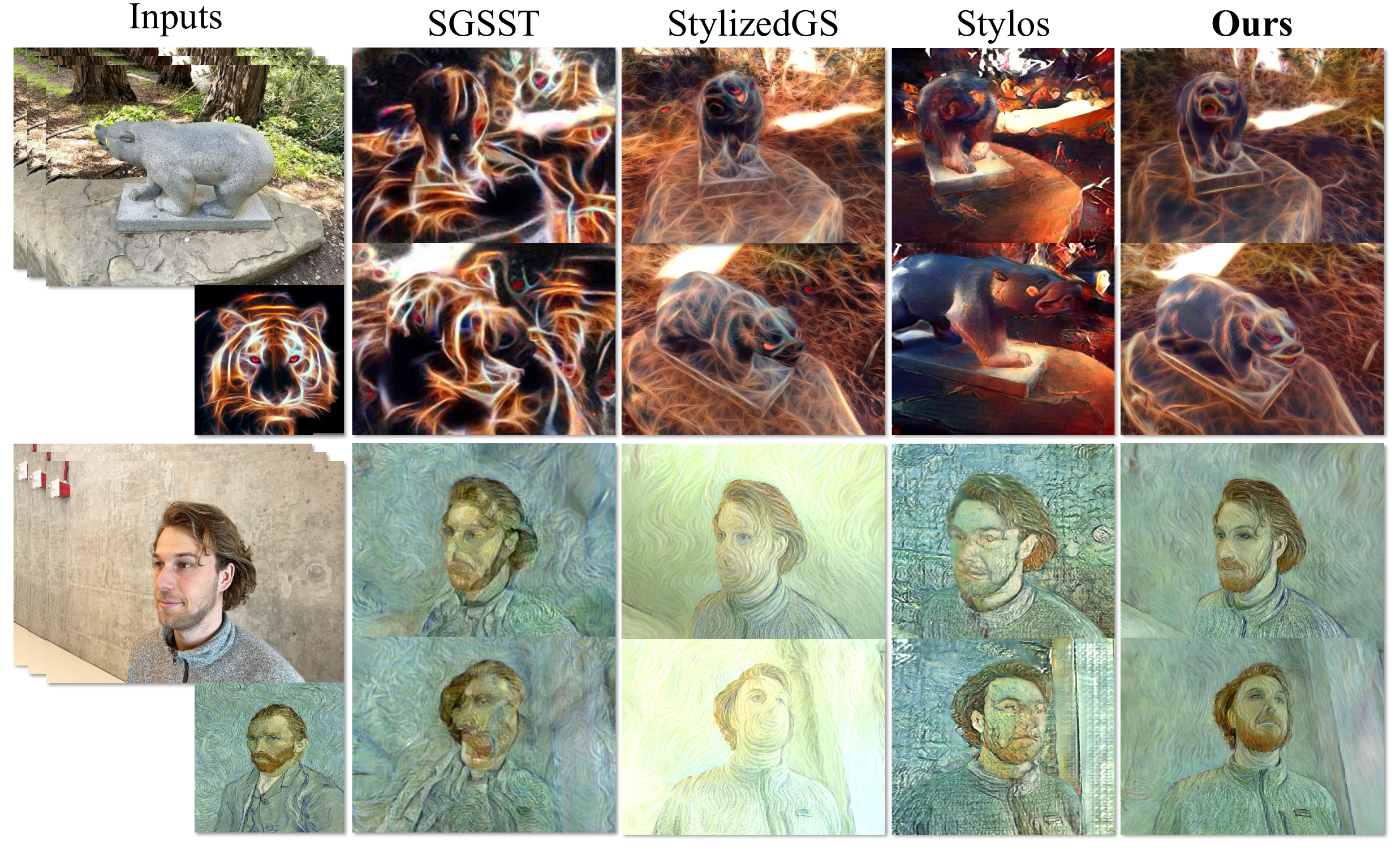}
    \caption{\textbf{Additional stylization results on the Instruct-NeRF2NeRF dataset.} DCGS preserves content structure while applying strong artistic styles. \textbf{(Please zoom in for details.)}}
    \Description{Additional qualitative stylization results on Instruct-NeRF2NeRF scenes.}
    \label{fig:sup-quality-in2n}
\end{figure*}

\begin{figure*}[t]
    \centering
    \includegraphics[width=0.75\linewidth]{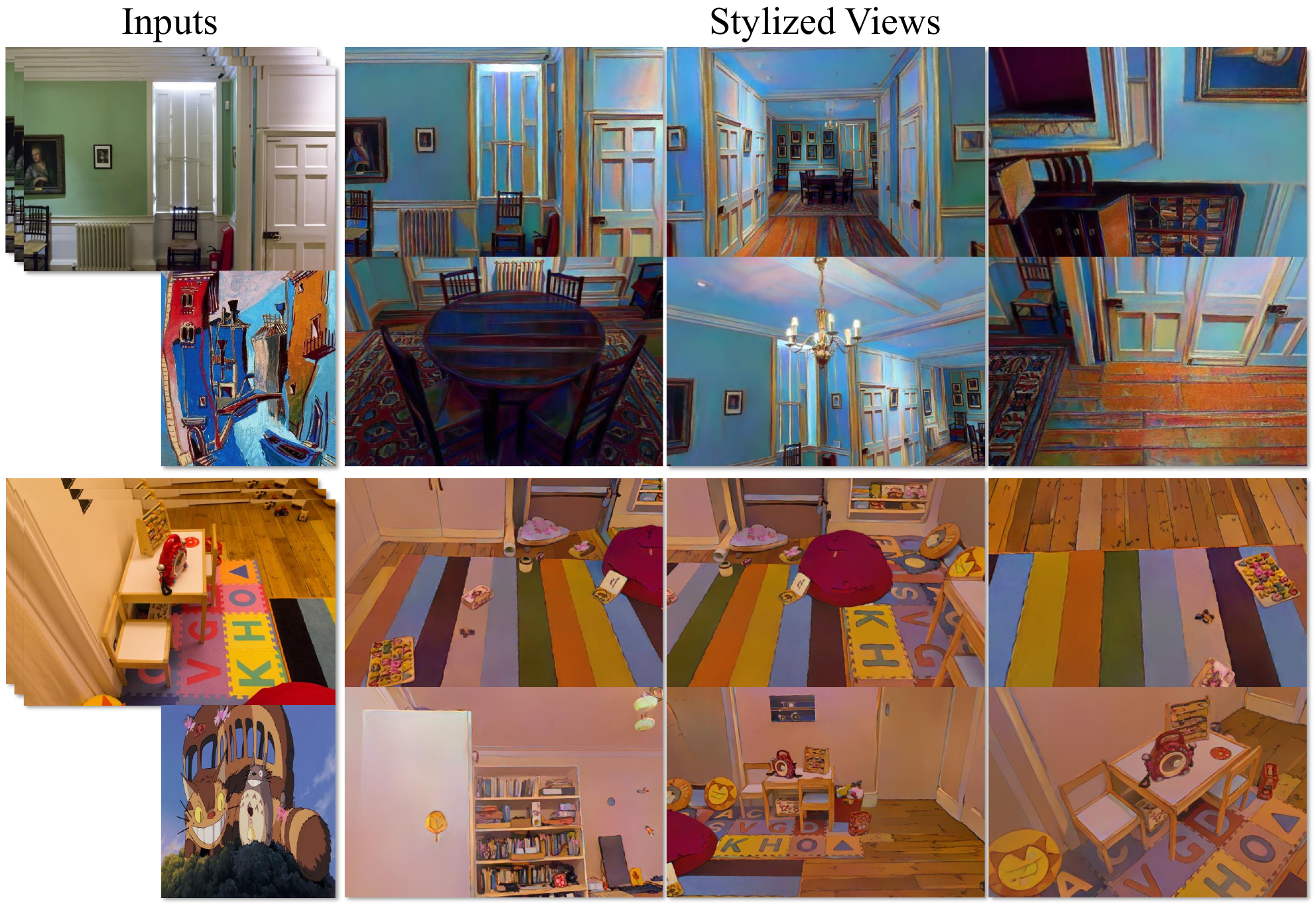}
    \caption{\textbf{Additional stylization result on the Deep Blending dataset.} The result shows that DCGS can transfer artistic appearance to indoor scenes while retaining recognizable structure. \textbf{(Please zoom in for details.)}}
    \Description{Additional qualitative stylization result on a Deep Blending scene.}
    \label{fig:sup-quality-db}
\end{figure*}

\noindent \textbf{Additional Dataset Results.}
Fig.~\ref{fig:sup-quality-tt}, Fig.~\ref{fig:sup-quality-360}, Fig.~\ref{fig:sup-quality-in2n}, and Fig.~\ref{fig:sup-quality-db} provide additional qualitative results on Tanks \& Temples, Mip-NeRF 360, Instruct-NeRF2NeRF, and Deep Blending scenes.
These examples cover object-centric, unbounded, instruction-edited, and indoor scenes.

\begin{figure*}[t]
    \centering
    \includegraphics[width=0.75\linewidth]{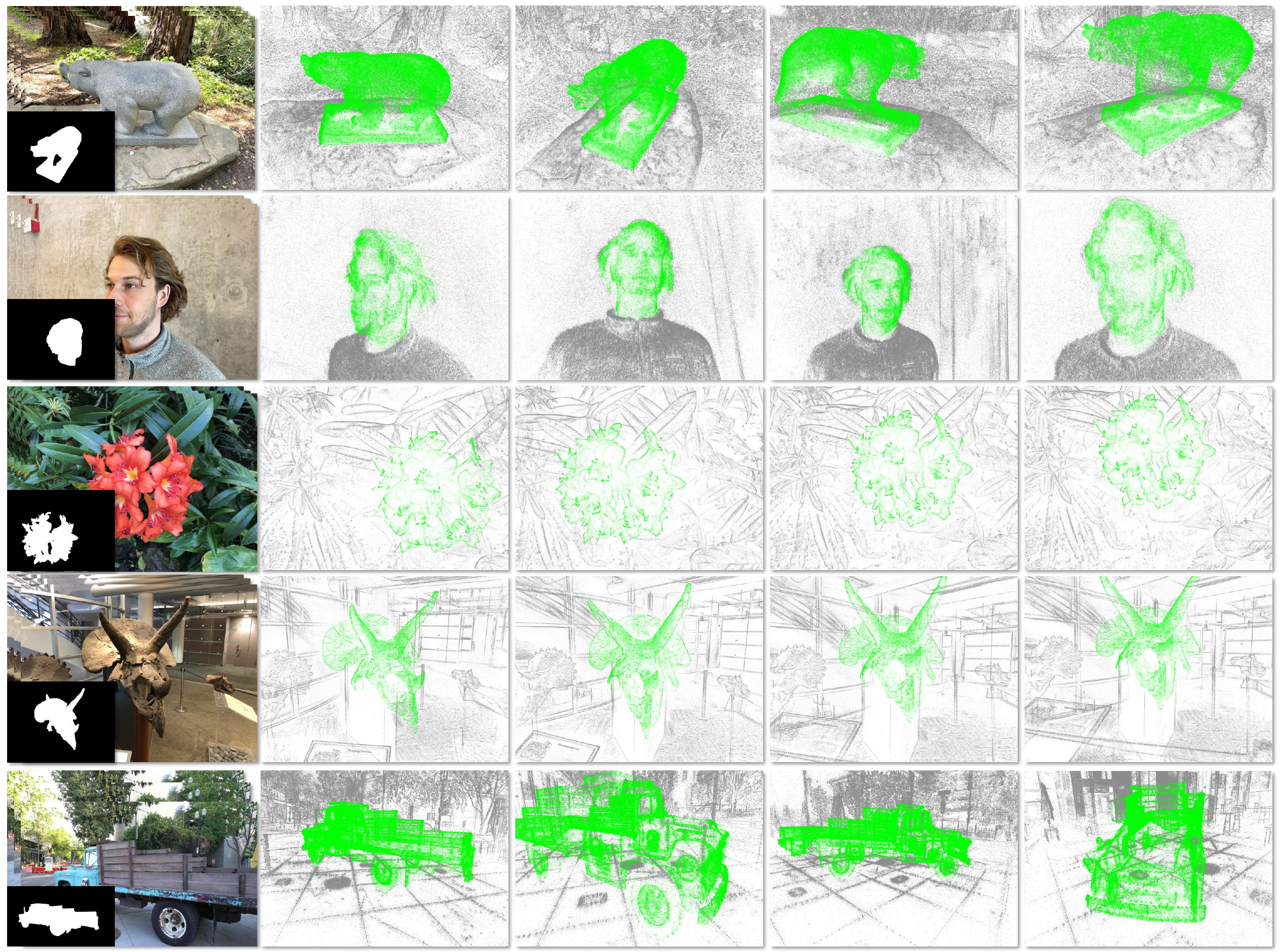}
    \caption{\textbf{Visualization of 3D Semantic Anchoring.} Our method lifts propagated 2D masks into a coherent 3D semantic field through depth-aware multi-view voting. Green points indicate activated foreground Gaussians used for local stylization, while gray points indicate background Gaussians that are protected during optimization. \textbf{(Please zoom in for details.)}}
    \Description{Visualization of foreground and background Gaussian primitives after 3D Semantic Anchoring.}
    \label{fig:semantic-anchoring-results}
\end{figure*}

\noindent \textbf{3D Semantic Anchoring Results.}
Fig.~\ref{fig:semantic-anchoring-results} visualizes the intermediate results of 3D Semantic Anchoring.
By aggregating depth-aware votes across views, DCGS builds a coherent 3D semantic field and suppresses occasional mask leakage or boundary noise.
The resulting anchors provide precise spatial support for local stylization while protecting non-target regions during optimization.

\begin{figure*}[t]
    \centering
    \includegraphics[width=1.0\linewidth]{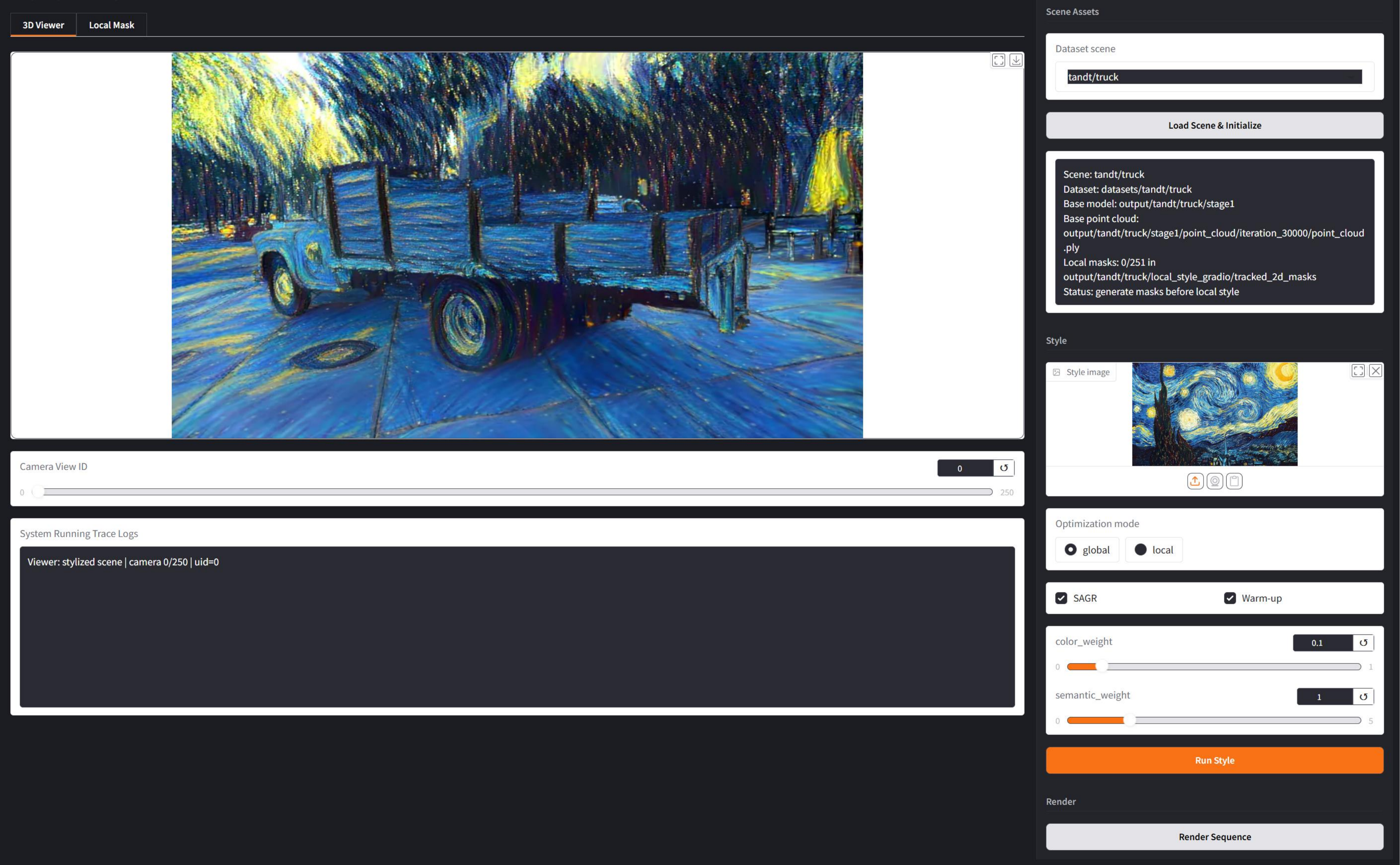}
    \caption{\textbf{User interface for DCGS.} The left panel serves as a rendered-view monitor where users can switch among loaded camera viewpoints, while the right workbench supports scene loading, reference-style selection, global/local stylization, foreground/background clicks for local mask generation, and train-view sequence rendering.}
    \Description{User interface screenshot showing a rendered-view monitor and controls for scene loading, style selection, local mask generation, and rendering.}
    \label{fig:interface}
\end{figure*}

\noindent\textbf{Practicality showcase.}
Beyond offline stylization, DCGS can be integrated into an interactive 3D content creation workflow.
As shown in Fig.~\ref{fig:interface}, users can load a reconstructed 3DGS scene, choose a reference style, and switch between global and local stylization modes.
This workflow demonstrates the practical potential of DCGS for controllable 3D asset editing, virtual content creation, and immersive scene design.

\end{document}